\documentclass{article} 
\ifdefined\pdfminorversion\pdfminorversion=7\relax\fi
\usepackage{iclr2027_conference,times}
\usepackage{wrapfig}
\usepackage{caption}  
\usepackage{graphicx}
\usepackage{booktabs} 
\usepackage{multirow} 
\usepackage{tabularx}
\usepackage[table]{xcolor}
\usepackage{amssymb}

\newcommand{\ours}{NaviWAM}

\usepackage{xcolor}
\usepackage{soul}

\sethlcolor{blue!15}

\definecolor{myblue}{HTML}{dbe8f5}
\definecolor{mygreen}{HTML}{009900}

\definecolor{BestColor}{HTML}{ffffff}
\definecolor{SecondColor}{HTML}{ffffff}

\definecolor{rowcolor}{rgb}{0.898,0.949,0.969}
\AtBeginDocument{
  \setlength{\dblfloatsep}{2pt plus 1pt minus 1pt}
  \setlength{\dbltextfloatsep}{4pt plus 1pt minus 1pt}
}

\usepackage{graphicx}
\usepackage{booktabs}
\usepackage{multirow}
\usepackage{wrapfig}

\usepackage{amsmath,amsfonts,bm}

\def\eqref#1{equation~\ref{#1}}

\def\1{\bm{1}}

\DeclareMathAlphabet{\mathsfit}{\encodingdefault}{\sfdefault}{m}{sl}
\SetMathAlphabet{\mathsfit}{bold}{\encodingdefault}{\sfdefault}{bx}{n}

\usepackage[hidelinks]{hyperref}
\usepackage{url}

\title{NaviWAM: Coupled World–Action Prediction for Embodied Navigation}

\iclrfinalcopy
\ificlrfinal
  \hypersetup{
    pdftitle={NaviWAM: Coupled World–Action Prediction for Embodied Navigation},
    pdfauthor={Lu Yue, Jiahang Liu, Siyuan Li, Pengju Tian, Qi Su, Zirui Zhou,
      Tianyu Xu, Minghan Li, Wenbo Cui, Zhiyong Wang, Ruochen Xu, Feitian Zhang,
      Zhizheng Zhang, He Wang}
  }
\fi

\newcommand{\openreview}[3]{%
  \href{https://openreview.net/profile?id=\string~#2}{\textbf{#1}}\textsuperscript{\mdseries #3}}
\author{%
  \openreview{Lu Yue}{Lu_Yue1}{1}\thanks{These authors contributed equally to this work and share first authorship.}\qquad
  \openreview{Jiahang Liu}{Jiahang_Liu2}{1,3}\footnotemark[1]\qquad
  \openreview{Siyuan Li}{Siyuan_Li42}{1,3}\footnotemark[1]\qquad
  \openreview{Pengju Tian}{Pengju_Tian1}{4,3}\footnotemark[1]\qquad
  \openreview{Qi Su}{Qi_Su3}{1,3}\footnotemark[1]\\[1pt]
  \openreview{Zirui Zhou}{Zirui_Zhou6}{2,3}\qquad
  \openreview{Tianyu Xu}{Tianyu_Xu4}{1,3}\qquad
  \openreview{Minghan Li}{Minghan_Li5}{3}\qquad
  \openreview{Wenbo Cui}{Cui_Wenbo1}{3}\qquad
  \openreview{Zhiyong Wang}{Zhiyong_Wang7}{3}\\[1pt]
  \openreview{Ruochen Xu}{Ruochen_Xu2}{3}\qquad
  \openreview{Feitian Zhang}{Feitian_Zhang1}{1}\qquad
  \openreview{Zhizheng Zhang}{Zhizheng_Zhang1}{3}\thanks{Corresponding authors.}\qquad
  \openreview{He Wang}{He_Wang5}{1,3}\footnotemark[2]\\[4pt]
  \textsuperscript{1}Peking University \quad
  \textsuperscript{2}Tsinghua University \quad
  \textsuperscript{3}Galbot \quad
  \textsuperscript{4}Renmin University of China%
}

\begin{document}
\maketitle

\begin{abstract}
Embodied navigation requires agents to translate task specifications
and evolving visual observations into executable motion.
Action labels supervise low-dimensional trajectories but do not directly constrain the richer visual changes along a route.
We introduce NaviWAM, a coupled world--action prediction framework that complements trajectory supervision with {next-frame feature prediction}. A vision--language model integrates the task with long-horizon visual history to condition a shared dual-stream predictor. The predictor supports two separately invoked tasks: trajectory prediction (Policy) and next-frame feature prediction (NF). Shared parameters and cross-stream attention allow NF supervision to update components used for navigation. Labeled navigation sequences supervise both tasks, while additional video--instruction pairs provide NF targets without trajectory annotations. The same objective supports offline target-domain video adaptation: target videos contribute NF supervision, while source trajectories retain Policy supervision through replay. At deployment, only the Policy task is sampled, without generating future visual observations. With separately trained vision-and-language and point-goal models, NaviWAM achieves competitive results across continuous navigation benchmarks. 
{Under matched data and optimization budgets, NF improves RxR-CE SR/SPL by 1.5/2.2 points, with additional videos contributing a further 3.2/2.4 points, reaching 63.6\%/52.5\%. On VLNVerse, video-based NF adaptation improves fine- and coarse-grained SR by 6.91 and 7.07 points, respectively, without target-scene trajectory supervision.}
\end{abstract}

\begin{figure*}[h]
\centering
\includegraphics[width=1.\linewidth]{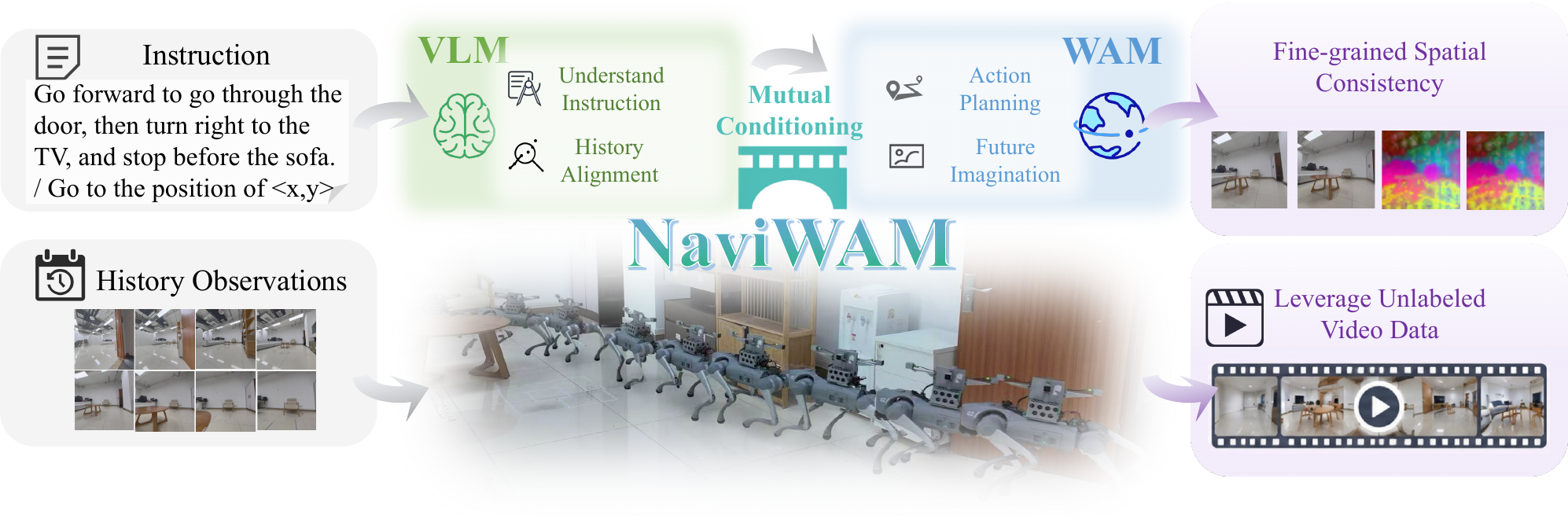}
\caption{
\textbf{NaviWAM learns navigation from waypoint labels and video.}
 A VLM encodes visual history with route instructions or relative-goal
 text. A shared dual-stream predictor learns waypoint generation and
 patch-level next-frame prediction. The visual objective uses additional
 videos during mixed training and is reused for subsequent adaptation
 without new waypoint supervision. Only waypoints are generated at deployment.
}
\label{fig:teaser}
\end{figure*}

\section{Introduction}
\label{sec:intro}
Embodied navigation policies must ground task specifications in an evolving visual environment and convert that understanding into executable motion. Large-scale navigation data and pretrained vision--language models (VLMs) have substantially advanced this capability \citep{Wang2023ScaleVLN,wei2025streamvln}. Most trajectory-supervised policies, however, receive a low-dimensional motion target at each decision. This target specifies where to move, but does not directly describe the spatially distributed visual changes observed along the route. Successive images therefore contain useful learning signals beyond those supplied by the trajectory coordinates. A trajectory-only objective also cannot directly exploit videos for which a compatible action representation is unavailable.

Predictive learning offers a way to use this additional information. Recent world--action models combine action prediction with future-state supervision, and extend learning to videos without trajectory annotations \citep{Azuma2026NavWAM,Yang2026WAMNav,Zhang2026FutureNav,Zhou2026UniNav}. For long-horizon navigation, the challenge is not simply to predict a future image: the prediction should relate local scene changes to the task and the agent's observation history. The current view alone may not reveal which part of an instruction is relevant, or whether a landmark has already been passed. At the same time, a global image descriptor can discard the local visual structure needed to distinguish different regions of the scene. These considerations motivate a predictive objective that is both task--history conditioned and spatially resolved.

We introduce \emph{NaviWAM}, which couples \emph{trajectory prediction (Policy)} with \emph{next-frame feature prediction (NF)} through shared predictive components. A VLM integrates task specifications with observation history selected by Temporal--Diversity Hybrid Sampling (TDHS). Its hidden states and the current image features condition a dual-stream Multimodal Diffusion Transformer (MMDiT) \citep{Esser2024MMDiT}. {The Policy task predicts a local trajectory, while the
NF task predicts visual features of a subsequent frame.
In our default configuration, NF targets retain the
encoder's spatial patch grid, providing localized visual
supervision without requiring RGB reconstruction.}

The two tasks use the same backbone but are invoked separately. Policy calls use a learned future-feature placeholder, so trajectory prediction does not depend on generating a future observation. NF calls use learned action queries rather than recorded trajectories, allowing training from video--instruction pairs without action labels. Within each call, joint attention connects the visual and action streams. Across calls, both losses update the shared predictor and the trainable VLM conditioning layers. Thus, NF supervision can affect the representations used for trajectory prediction while Policy supervision continues to teach the trajectory interface.

We use this design in two stages. Stage I combines labeled navigation sequences, which supervise both Policy and NF, with additional Internet video--instruction pairs~\citep{han2025roomtour3d, li2025sekai} for NF. Stage II reuses NF for offline adaptation to target scenes, together with part of Stage I data replay. 
Notably, target-scene action labels are not collected; Stage I source replay preserves an explicit action-learning signal throughout adaptation. The adapted model is evaluated on held-out scenes in the target domain, with no scene overlap between adaptation videos and val-unseen evaluation. At deployment, it samples only the Policy task while retaining both streams of the shared predictor.

Experiments with separately trained VLN and PointGoal models evaluate navigation performance, training objectives, visual representations, history selection, and data composition. Under matched Policy-supervised and total optimizer updates, adding NF to the same Habitat corpus improves RxR-CE SR/SPL from 58.9/47.9 to 60.4/50.1. Additional video supervision further increases performance to 63.6/52.5. Target-scene NF adaptation improves fine-/coarse-grained VLNVerse SR/SPL by 6.91/11.88 and 7.07/6.04 points, respectively.
Our contributions are twofold:
\begin{itemize}
\item A task- and history-conditioned navigation framework that couples trajectory prediction with patch-level NF prediction through a shared dual-stream predictor, allowing visual supervision to complement action learning without future visual generation at deployment. Controlled architectural ablations further demonstrate the benefit of shared prediction over separate Policy and NF predictors.
\item A two-stage learning scheme that applies the same NF objective to additional video experience and offline target-domain video adaptation, supported by navigation benchmarks and analyses of the training objectives, representations, history, and data mixtures.
\end{itemize}


\begin{figure*}[t]
\centering
\includegraphics[width=1.\linewidth]{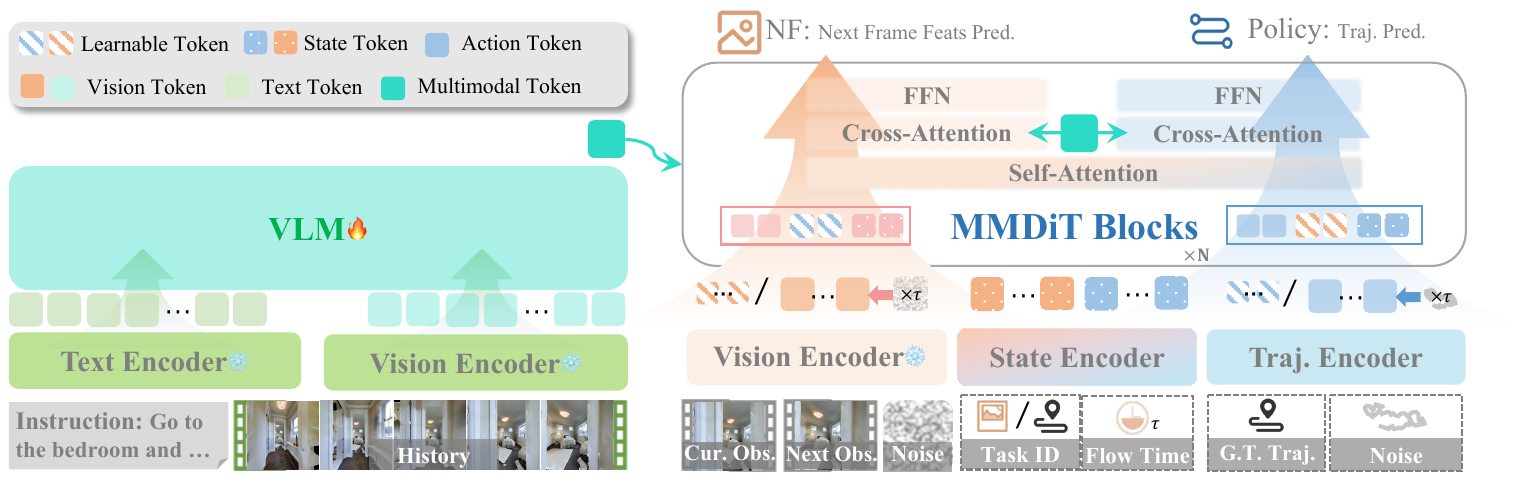}
\caption{\textbf{NaviWAM architecture.} The VLM integrates task text and selected history, and its hidden states condition a shared dual-stream predictor through cross-attention. Joint self-attention connects visual and action tokens. Policy calls use a noisy trajectory and a future-feature placeholder; NF calls use noisy next-frame features and learned action queries. Task and flow-time embeddings select the prediction objective. VLM embeddings and vision encoders are frozen, while language blocks, the multimodal projector, and WAM are trained.}
\label{fig:main}
\end{figure*}

\section{Related Work}
\label{sec:related}
\subsection{Embodied Navigation}
Navigation requires instruction grounding, memory of previous observations, and spatially coherent decisions. Recurrent and history-aware transformers, together with metric or topological representations, address complementary parts of this problem \citep{Hong2021VLNBERT,Chen2021HAMT,An2023BEVBert,Chen2022DUET,liu2026spannav}. Large-scale data and VLM-based policies extend the range of visual and linguistic conditions that an agent can handle \citep{Wang2023ScaleVLN,zhang2024navid,wei2025streamvln}, while goal-conditioned policies study transferable local navigation \citep{wijmans2020ddppo,cai2025navdp}. NaviWAM builds on task-conditioned trajectory prediction, with an additional NF objective that uses visual changes along a route as direct training targets.

Adaptation addresses a related but distinct question: how to improve a trained agent after receiving experience from a deployment environment. FSTTA studies online adaptation with unlabeled test samples, and NavMorph evolves contextual memory within a predictive navigation model \citep{nwreviewGao2024FSTTA,nwreviewYao2025NavMorph}. NaviWAM instead performs offline optimization on target-scene video--instruction pairs before evaluation, retaining labeled source replay. Its adapted results measure performance on held-out routes after target-scene exposure, rather than online learning during execution or generalization without such exposure.

\subsection{Predictive Learning for Navigation}
NavWAM combines future observations, action chunks, and goal-progress values, while WAM-Nav uses asymmetric visual and action horizons \citep{Azuma2026NavWAM,Yang2026WAMNav}. AstraNav-World and WNM-3D also investigate visual--action prediction for VLN \citep{Chen2025AstraNavWorld,Huang2026WNM3D}. FutureNav combines policy learning with forward/inverse dynamics and pooled future spatial features, using the policy alone at inference by default \citep{Zhang2026FutureNav}. UniNav trains with trajectory-labeled sequences and videos without trajectory labels; its fast variant removes future-video tokens at inference \citep{Zhou2026UniNav}. In manipulation, LDA-1B provides the task-conditioned dual-stream latent-prediction design on which we build, and Fast-WAM separates video co-training from test-time future imagination \citep{Lyu2026LDA,Yuan2026FastWAM}.

NaviWAM studies this predictive paradigm in long-horizon navigation. Its focus is the combination of task--history conditioning, patch-level NF targets, and a predictor shared with the Policy task. The same NF interface accepts heterogeneous video--instruction pairs during initial training and target-scene adaptation. This positions the contribution in how predictive supervision is used for navigation across the two stages, rather than in dual-stream modeling or rollout-free inference alone.

\section{Method}
\label{sec:method}
\subsection{Overview}
\label{sec:overview}

At decision step $t$, the agent receives an RGB observation $\mathbf I_t$ and task text $\textbf{L}$. For vision-and-language navigation (VLN), $\textbf{L}$ is an unchanging route instruction; for PointGoal, $\textbf{L}_t$ expresses the real-time relative goal. 
Given the observation history $[\mathbf I_0,\ldots,\mathbf I_t]$, we first apply the history sampling strategy to obtain a compact history
$\mathbf O_{\leq t}=[\mathbf I_{t_1},\ldots,\mathbf I_{t_{k_{\mathrm h}-1}},\mathbf I_t]$.
Conditioned on $\mathbf O_{\leq t}$, the agent predicts a local trajectory
$\mathbf A_t=[\boldsymbol a_{t,1},\ldots,\boldsymbol a_{t,k_{\mathrm a}}]^\top
\in\mathbb R^{k_{\mathrm a}\times3}$,
where each row contains normalized planar motion and heading components in an egocentric frame. A controller converts the denormalized trajectory into executable motion, and the agent replans as new observations arrive.

As illustrated in Figure~\ref{fig:main}, NaviWAM couples a navigation policy with a next-frame feature prediction objective within a shared world--action module (WAM). Given the task instruction, long-horizon observation history, current visual observation, and task-specific state input, NaviWAM supports two conditional prediction tasks:
\begin{equation}
\mathbf A_t
=
\mathrm{NaviWAM}_{\mathrm{Policy}}
\left(
\mathbf O_{\leq t},
\mathbf L,
\mathbf S^{\text{p}}_t
\right),
\mathbf V_{t+1}
=
\mathrm{NaviWAM}_{\mathrm{NF}}
\left(
\mathbf O_{\leq t},
\mathbf L,
\mathbf S^{\text{v}}_t
\right),
\label{eq:overview-tasks}
\end{equation}
where the Policy task predicts a local navigation trajectory, while the NF task predicts patch-level visual features of a subsequent frame. The two tasks use task-specific inputs and output heads while sharing the main predictive backbone, allowing next-frame supervision to improve shared representations without requiring trajectory labels. The detailed construction of the visual history, task conditioning, and task-specific inputs is introduced in the following sections.

\subsection{VLM-Based Task--History Conditioning}
\label{sec:task_context}
\paragraph{Temporal--Diversity Hybrid Sampling.}
Long routes contain both recent observations relevant to immediate motion and earlier views useful for instruction grounding. TDHS combines these sources within a budget of up to $k_{\mathrm{h}}$ frames, including the current observation. Its temporal component follows the recency-based forgetting strategy of NavFoM \citep{zhang2025embodied}. Its diversity component selects visually distinct past observations, reducing redundancy among similar views.
For each image, we mean-pool and normalize the VLM vision tokens, apply a fixed-seed projection dimensions $d_{\text{h}}$, and normalize again to obtain a descriptor $\boldsymbol z_i$. Diversity selection starts from the current frame, $\mathcal B_t=\{t\}$, and repeatedly adds the past frame most distant from its nearest selected descriptor:
\begin{equation}
i^\star=\underset{i\in\{0,\ldots,t-1\}\setminus\mathcal B_t}{\arg\max}
\;\min_{j\in\mathcal B_t}(1-\boldsymbol z_i^\top\boldsymbol z_j).
\label{eq:history_sampling}
\end{equation}
We merge the temporal and diversity selections, remove duplicates, and arrange the retained observations chronologically to form $\mathbf{O}_{\leq t}$. Selection uses only observations available by step $t$. The compact descriptors determine which frames to retain; the VLM still processes the selected frames through its native visual-token pathway, see Appendix~\ref{app:history} for details.

\paragraph{Task--history context and trainable modules.}

Qwen3-VL-4B \citep{bai2025qwen3vl} jointly processes the task and selected observations:
\begin{equation}
\mathbf H_t=\operatorname{VLM}_{\mathrm{last}}(\mathbf{L},\mathbf{O}_{\leq t}).
\label{eq:multimodal_context}
\end{equation}
We use the full final-layer hidden-state sequence as WAM's cross-attention context, rather than requiring an intermediate textual plan. The VLM's \emph{token embeddings and vision encoder are frozen}, whereas its \emph{language blocks and multimodal projector are trainable}. Thus, both Policy and NF losses can refine the task--history representation through the trainable conditioning pathway. 

\subsection{Coupled World--Action Prediction}
\label{sec:coupled_prediction}
WAM uses a dual-stream MMDiT \citep{Esser2024MMDiT}. Visual and action tokens retain stream-specific transformations while exchanging information through joint self-attention; both streams attend to $\mathbf H_t$. A task identifier $q\in\{\mathrm{Policy},\mathrm{NF}\}$ and flow time $\tau\in[0,1]$ modulate the blocks through adaptive layer normalization. Task conditioning lets the same backbone operate on two target spaces: local trajectories and next-frame feature grids.

\paragraph{Next-frame visual feature targets.}
A frozen encoder supplies the current visual input:
\begin{equation}
\mathbf V_t=\operatorname{Enc}_{\mathrm v}^{\mathrm{wam}}(\mathbf I_t),\qquad
\mathbf V_{t+1}^{\mathrm{gt}}=\operatorname{Enc}_{\mathrm v}^{\mathrm{wam}}(\mathbf I_{t+1}).
\label{eq:wam_visual_features}
\end{equation}
We use DINOv2~\citep{oquab2024dinov2} as $\operatorname{Enc}_{\mathrm v}^{\mathrm{wam}}(\cdot)$ by default and retain its $n_{\mathrm v}\times d_{\mathrm v}$ patch grid. Predicting this grid provides a target for each image region instead of collapsing the frame into one pooled vector. The objective operates in feature space and does not reconstruct RGB pixels. Here, $t+1$ denotes the next ground-truth frame from the reference path used as a prediction target. Flow time $\tau$ is a separate variable governing the generative process.

\paragraph{Flow-matching formulation.}
Let $\mathbf Y_t^{\mathrm{Policy}}=\mathbf A_t^{\mathrm{gt}}$ and $\mathbf Y_t^{\mathrm{NF}}=\mathbf V_{t+1}^{\mathrm{gt}}$. For either task, we interpolate between standard Gaussian noise $\mathbf N^q$ and the corresponding target:
\begin{equation}
\mathbf Y_{t,\tau}^q=(1-\tau)\mathbf N^q+\tau\mathbf Y_t^q.
\label{eq:flow_interpolation}
\end{equation}
The predictor estimates the velocity $\mathbf Y_t^q-\mathbf N^q$ along this path. Only the selected target is noised; the current-frame features remain clean in both tasks.

\paragraph{Task-specific inputs.}

The visual input merges current and next-frame features by concatenating them along the channel dimension before projection. When no future feature is supplied, a learned token is repeated over the patch grid to form $\mathbf P^{\mathrm v}\in\mathbb R^{n_{\mathrm v}\times d_{\mathrm v}}$. Likewise, learned action queries $\mathbf P^{\mathrm a}$ replace the trajectory input when no trajectory is supplied. For each prediction task $q$, a state encoder jointly encodes the task identity and flow time $\tau$ into a state representation $\mathbf S_t^{q}$, yielding the two task-specific WAM calls:
\begin{equation}
\begin{aligned}
\widehat{\mathbf F}_{t,\tau}^{\mathrm{Policy}}
 &=\operatorname{WAM}_{\mathrm a}\!\left(
 [\mathbf V_t;\mathbf P^{\mathrm v}],
 \operatorname{Enc}_{\mathrm{traj}}(\mathbf Y_{t,\tau}^{\mathrm{Policy}},\tau),
 \textbf{S}^{\mathrm{Policy}}_t,\mathbf H_t\right),\\
\widehat{\mathbf F}_{t,\tau}^{\mathrm{NF}}
 &=\operatorname{WAM}_{\mathrm v}\!\left(
 [\mathbf V_t;\mathbf Y_{t,\tau}^{\mathrm{NF}}],\mathbf P^{\mathrm a},
 \textbf{S}^{\mathrm{NF}}_t,\mathbf H_t\right).
\end{aligned}
\label{eq:prediction_tasks}
\end{equation}
Here, $\operatorname{WAM}_{\mathrm a}(\cdot)$ and $\operatorname{WAM}_{\mathrm v}(\cdot)$ select the action and visual output heads of the same backbone. $\operatorname{Enc}_{\mathrm{traj}}(\cdot)$ is the trajectory encoder. A Policy call receives a noisy trajectory and a future-feature placeholder, then supervises only the trajectory velocity. An NF call receives a noisy next-frame feature grid and learned action queries, then supervises only the feature velocity. Consequently, Policy prediction never requires a target or generated future frame, and NF prediction never requires a recorded trajectory.

\paragraph{How NF supervision reaches the policy.}
Both streams participate in each call. During NF prediction, the learned action queries interact with visual tokens through joint attention, so the NF loss can update the shared action-stream transformations as well as the visual stream. It also reaches the trainable VLM language blocks and projector through $\mathbf H_t$. These components are reused in Policy prediction. The trajectory input encoder and output head, in contrast, receive their direct supervision from the Policy loss. This distinction explains why videos can improve shared navigation representations without replacing trajectory supervision. Our use of \emph{coupled} refers to this parameter sharing and cross-stream interaction, rather than joint sampling of physically constrained action--future pairs. Appendix~\ref{app:coupling} gives the supervision paths in more detail.

\subsection{Training, Adaptation, and Inference}
\label{sec:training_adaptation}
\paragraph{Task objectives.}
Write $f_q(\mathbf X,\tau;\mathbf H_t,\mathbf V_t)$ for the complete task-$q$ velocity predictor in ~\eqref{eq:prediction_tasks}. For a task-specific collection dataset $\mathcal D_q$, the flow-matching loss is:
\begin{equation}
\mathcal L_q(\mathcal D_q)=
\mathbb E_{\mathcal D_q,\tau\sim p_\tau,\mathbf N^q}
\!\left[\operatorname{mse}\!\left(
 f_q(\mathbf Y_{t,\tau}^q,\textbf{S}^{q}_t,\mathbf H_t,\mathbf V_t),
 \mathbf Y_t^q-\mathbf N^q\right)\right],
\label{eq:prediction_losses}
\end{equation}
where MSE averages over target entries and $p_\tau$ specifies flow-time sampling.

\paragraph{Stage I: learning from trajectories and videos.}
Labeled navigation sequences provide both trajectory targets and subsequent frames. Additional video--instruction pairs provide subsequent frames but no Policy targets. The two sources are combined as:
\begin{equation}
\mathcal L_{\mathrm I}=
\mathcal L_{\mathrm{Policy}}(\mathcal D_{\mathrm{Policy}}^{\mathrm I})
+\lambda_1\mathcal L_{\mathrm{NF}}(\mathcal D_{\mathrm{NF}}^{\mathrm I}),
\qquad\lambda_1>0,
\label{eq:joint_training}
\end{equation}
where $\mathcal D_{\mathrm{Policy}}^{\mathrm I}$ contains labeled navigation samples and $\mathcal D_{\mathrm{NF}}^{\mathrm I}$ contains their associated observations together with additional video--instruction pairs. Policy supervision anchors the generated trajectory representation, while NF adds a spatially resolved learning signal from both data sources.

\paragraph{Stage II: offline target-domain scene NF adaptation.}
After Stage~I, we adapt the model using target-domain scene
video--instruction pairs alongside source-navigation and
Internet-video replay. Let
$\mathcal D_{\mathrm{Policy}}^{\mathrm{ret}}$ and
$\mathcal D_{\mathrm{NF}}^{\mathrm{ret}}$ denote retained
source-navigation samples for Policy and NF training,
respectively, and let $\mathcal D_{\mathrm{NF}}^{\mathrm{web}}$
and $\mathcal D_{\mathrm{NF}}^{\mathrm{tgt}}$ denote replayed
Internet and target-domain scene video--instruction pairs for NF.
The Stage~II objective is
\begin{equation}
\mathcal L_{\mathrm{II}}
=
\mathcal L_{\mathrm{Policy}}
\left(\mathcal D_{\mathrm{Policy}}^{\mathrm{ret}}\right)
+
\lambda_2\mathcal L_{\mathrm{NF}}\!\left(
\mathcal D_{\mathrm{NF}}^{\mathrm{ret}}
\cup
\mathcal D_{\mathrm{NF}}^{\mathrm{web}}
\cup
\mathcal D_{\mathrm{NF}}^{\mathrm{tgt}}
\right),
\qquad \lambda_2>0.
\label{eq:adaptation_loss}
\end{equation}
Here, $\cup$ denotes sampled mixtures without implying equal
source weights. Policy supervision comes exclusively from
source replay, while Internet and target-domain scene videos provide
only NF supervision. Policy remains the trajectory-generating
task at evaluation.

The shared Policy--NF architecture allows next-frame supervision
to update predictive components also used for trajectory
prediction. This enables adaptation from target-domain scene
video--instruction pairs without target-domain scene trajectory labels,
while source replay retains Policy supervision. In practice,
this offers a route to adapting navigation models using
low-cost human-recorded walkthroughs rather than
trajectory-labeled robot demonstrations.

To evaluate this capability under a source-to-target domain
shift, we use VLN-CE navigation data in Habitat as the Stage~I
source and the Isaac scenes used by VLNVerse as the adaptation
target. The source scenes are real-world reconstructions
with relatively spacious residential layouts, preserving
real-world appearance and spatial structure despite
reconstruction artifacts. In contrast, the target scenes
feature more compact layouts and different lighting and
visual appearance (see Figure~\ref{fig:data} in Section~\ref{sec:experiments}). As a synthetic proxy for human-recorded
walkthroughs, we collect target-domain scene video--instruction pairs
along planned trajectories with camera jitter and variable
traversal speeds. Collection routes are independent of
evaluation routes, and the planned trajectories are withheld
from Policy supervision. 
This defines offline
\emph{target-domain video adaptation on held-out routes};
Appendix~\ref{app:video-data} details the collection and
supervision protocol.

\paragraph{Inference.}
Sampling begins with $\widehat{\mathbf Y}_t^{q,(0)}=\mathbf N^q$. Using $k_{\mathrm s}$ Euler steps and $\tau_i=i/k_{\mathrm s}$, we update
\begin{equation}
\widehat{\mathbf Y}_t^{q,(i+1)}=
\widehat{\mathbf Y}_t^{q,(i)}+
\frac{1}{k_{\mathrm s}}f_q\!\left(
\widehat{\mathbf Y}_t^{q,(i)},\tau_i;\mathbf H_t,\mathbf V_t\right).
\label{eq:prediction_integration}
\end{equation}
Navigation samples only $q=\mathrm{Policy}$, then denormalizes the predicted trajectory for execution. The visual stream still processes current features and the learned placeholder, but the NF task is not sampled. This separates using future-frame supervision \emph{during learning} from generating future observations \emph{during control}.

\section{Experiments}
\label{sec:experiments}
In this section, we first evaluate navigation performance with separately trained VLN and PointGoal models. We then examine how additional video data, target-scene NF adaptation, the prediction objectives, visual representations, and history selection affect performance.

\subsection{Experimental Setup}
\label{sec:experimental-setup}

\noindent\textbf{Training Dataset.}
For VLN, our policy corpus contains approximately 2.3M processed samples from R2R-CE and RxR-CE, each with an instruction, observations, and a trajectory target. These sequences support both Policy and NF training. Additional NF data come from RoomTour3D \citep{han2025roomtour3d}, Sekai \citep{li2025sekai}, and our Isaac video--instruction collection. At the largest mixture, the additional data comprise approximately 0.3M RoomTour3D samples, 0.3M Sekai samples, and the remaining 0.78M Isaac samples, totaling 1.38M. This is 60\% of the Policy-data volume, yielding a Policy-to-NF-data ratio of $1{:}1.6$ when policy-associated frames are included. These are processed training samples, not counts of unique raw videos. Additional sequences provide NF targets without trajectory supervision. Appendix~\ref{app:video-data} details the counts and synthetic-data pipeline.

\noindent\textbf{Tasks and benchmarks.}
VLN evaluation uses R2R-CE and RxR-CE validation-unseen \citep{Krantz2020BeyondTN,ku2020room}, together with fine- and coarse-grained VLNVerse \citep{lin2025vlnverse}. PointGoal follows the InternVLA-N1(S1) protocol on 40 InternScenes environments \citep{internvla2025,cai2025navdp,zhong2025internscenes}. VLNVerse-PG replaces instructions in VLNVerse-Fine-Unseen with relative goals; VLNVerse-PG-NPC adds moving NPC obstacles. For PointGoal, RGB-only describes the \emph{visual} input: the policy also receives the task-provided relative goal. We report success rate (SR) and success weighted by path length (SPL), as well as navigation error (NE), oracle success (OS), and normalized dynamic time warping (nDTW) where available \citep{anderson2018vision,ilharco2019general}. NE is measured in meters; other metrics are percentages. The target-domain video adaptation study uses the VLN model.

\noindent\textbf{Implementation details.}
NaviWAM uses Qwen3-VL-4B and a randomly initialized 256.6M-parameter WAM. The reported training run uses 32 H100 GPUs for approximately one day. Token embeddings and both visual encoders are frozen; the VLM language blocks, multimodal projector, and WAM are trainable. Detailed training and inference hyperparameters are provided in Appendix~\ref{app:parameter}. Benchmark tables compare the specified configurations using their reported observation modalities. Real-world examples use remote RTX 4090 inference and onboard trajectory execution; they are qualitative demonstrations.

%
%

\begin{table*}[t]
\centering
\small
\caption{\textbf{Comparison on continuous VLN benchmarks.}
Performance on the unseen splits of R2R-CE and RxR-CE. In \textit{Obs.}, Depth and Odom. indicate the use of depth and odometry during training and/or evaluation. Bold and underlined values denote the best and second-best results. For FutureNav, ``\textbf{0k}'' denotes training on VLN-CE expert trajectories without additional navigation data.}
\label{tab:vln-ce}

\resizebox{\textwidth}{!}{%
\begin{tabular}{lcccccccccc}
\toprule

\multirow{2}{*}{\textbf{Method}}
& \multicolumn{2}{c}{\textbf{Obs.}}
& \multicolumn{4}{c}{\textbf{R2R Val-Unseen}}
& \multicolumn{4}{c}{\textbf{RxR Val-Unseen}} \\

\cmidrule(lr){2-3}
\cmidrule(lr){4-7}
\cmidrule(lr){8-11}

& \textbf{Depth}
& \textbf{Odom.}
& \textbf{NE}$\downarrow$
& \textbf{OS}$\uparrow$
& \textbf{SR}$\uparrow$
& \textbf{SPL}$\uparrow$
& \textbf{NE}$\downarrow$
& \textbf{nDTW}$\uparrow$
& \textbf{SR}$\uparrow$
& \textbf{SPL}$\uparrow$ \\

\midrule

\multicolumn{11}{c}{\textit{Multi-view methods}} \\

CMA$^\ast$~\citep{Krantz2020BeyondTN}
& $\checkmark$ & $\checkmark$
& 6.20 & 52.0 & 41.0 & 36.0
& 8.76 & -- & 26.5 & 22.1 \\

ETPNav$^\ast$~\citep{an2024etpnav}
& $\checkmark$ & $\checkmark$
& \textbf{4.71} & 65.0 & 57.0 & 49.0
& 5.64 & -- & 54.7 & 44.8 \\

InstructNav~\citep{long2024instructnav}
& $\checkmark$ & $\checkmark$
& 6.89 & -- & 31.0 & 24.0
& -- & -- & -- & -- \\

\midrule

\multicolumn{11}{c}{\textit{Monocular methods}} \\

NaVid~\citep{zhang2024navid}
& -- & --
& 5.47 & 49.1 & 37.4 & 35.9
& -- & -- & -- & -- \\

Uni-NaVid~\citep{zhang2024uni}
& -- & --
& 5.58 & 53.3 & 47.0 & 42.7
& 6.24 & -- & 48.7 & 40.9 \\

NaVILA~\citep{cheng2024navila}
& -- & --
& 5.22 & 62.5 & 54.0 & 49.0
& 6.77 & -- & 49.3 & 44.0 \\

StreamVLN~\citep{wei2025streamvln}
& -- & --
& \underline{4.98} & 64.2 & 56.9 & 51.9
& 6.22 & -- & 52.9 & 46.0 \\

InternVLA-N1~\citep{internvla2025}
& $\checkmark$ & --
& \textbf{4.83} & 63.3
& \underline{58.2} & \underline{54.0}
& 5.91 & \textbf{65.3} & 53.5 & 46.1 \\

Qwen-VLA~\citep{wang2026qwenvla}
& -- & --
& 5.10 & \textbf{69.0} & 57.5 & 51.2
& 5.80 & -- & \underline{59.6} & 47.8 \\

NavFoM~\citep{zhang2025embodied}
& -- & --
& {5.01} & 64.9 & 56.2 & 51.2
& \underline{5.51} & {60.2} & 57.4 & \underline{49.4} \\

FutureNav-4B~(\textbf{0k})~\citep{Zhang2026FutureNav}
& -- & --
& 5.13 & 61.8 & 55.1 & 50.1
& 5.62 & 61.8 & 54.5 & 46.0 \\

FutureNav-8B~(\textbf{0k})~\citep{Zhang2026FutureNav}
& -- & --
& 5.15 & 61.6 & 55.5 & 51.4
& 5.93 & 59.8 & 53.3 & 45.4 \\

\rowcolor{rowcolor}
\textbf{\ours}
& -- & --
& {5.01} & \underline{67.4} & \textbf{59.8} & \textbf{54.7}
& \textbf{5.35}
& \underline{63.1}
& \textbf{63.6}
& \textbf{52.5} \\

\bottomrule
\end{tabular}%
}

\end{table*}
\begin{table*}[t]
\centering
\small
\caption{\textbf{Comparison on point-goal navigation.}
Performance on Sys1-PG Home, Sys1-PG Commercial, VLNVerse-PG, and VLNVerse-PG-NPC. VLNVerse-PG converts the instructions in VLNVerse-Fine-Unseen into point-goal inputs, while VLNVerse-PG-NPC further introduces moving NPCs as dynamic obstacles along the navigation routes. In \textit{Obs.}, S.RGB and Depth indicate the use of front-facing RGB observations and depth information, respectively.}
\label{tab:pg}

\resizebox{\textwidth}{!}{%
\begin{tabular}{lcccccccccc}
\toprule

\multirow{2}{*}{Method} 
& \multicolumn{2}{c}{\textbf{Obs.}}
& \multicolumn{2}{c}{\textbf{Sys1-PG Home}} 
& \multicolumn{2}{c}{\textbf{Sys1-PG Commercial}} 
& \multicolumn{2}{c}{\textbf{Vlnverse-PG}}
& \multicolumn{2}{c}{\textbf{Vlnverse-PG-NPC}} \\

\cmidrule(lr){2-3}
\cmidrule(lr){4-5} 
\cmidrule(lr){6-7} 
\cmidrule(lr){8-9}
\cmidrule(lr){10-11}

& S.RGB & Depth
& SR$\uparrow$ & SPL$\uparrow$ 
& SR$\uparrow$ & SPL$\uparrow$ 
& SR$\uparrow$ & SPL$\uparrow$
& SR$\uparrow$ & SPL$\uparrow$ \\

\midrule

DD-PPO~\cite{wijmans2020ddppo} 
& $\checkmark$ & $\checkmark$
& 0.4  & 0.4  & 5.3  & 5.2
& -- & --
& -- & -- \\
LoGoPlanner~\cite{peng2025logoplanner} 
& $\checkmark$ & $\checkmark$
& 57.3 & 52.4 & 67.1 & 63.9
& --  & --
& -- & --\\
InternVLA-N1(S1)~\cite{internvla2025} 
& $\checkmark$ & $\checkmark$
& 60.0 & \underline{55.6} & 71.4 & 68.2
& --  & --
& -- & -- \\
NavDP~\cite{cai2025navdp}
& $\checkmark$ & $\checkmark$
& \underline{60.3} & 54.7 & \underline{74.1} & 70.5
& 83.6 & 83.2
& 71.9 & 71.6\\

\ours~w/o NF
& $\checkmark$ & --
& {74.4}  & {68.4}
& {70.8} & {68.7}
& {83.2} & {80.1}
& {75.9} & {70.7} \\
\rowcolor{rowcolor}
\textbf{\ours} 
& $\checkmark$ & --
& \textbf{77.4}  & \textbf{70.2}
& \textbf{74.7} & \textbf{71.7}
& \textbf{87.0} & \textbf{83.7}
& \textbf{81.1} & \textbf{78.5} \\

\bottomrule
\end{tabular}%
}

\end{table*}

\subsection{Benchmark Results}
\label{sec:benchmark-results}

\begin{figure}[t]
\centering

\begin{minipage}[t]{0.36\textwidth}
\vspace{0pt}
\centering

\providecolor{rowcolor}{RGB}{242,246,250}
\providecommand{\ours}{NaviWAM}

\scriptsize
\setlength{\tabcolsep}{1.5pt}
\renewcommand{\arraystretch}{1.30}
\setlength{\extrarowheight}{0pt}

\resizebox{\linewidth}{!}{%
\begin{tabular}{@{}lccccc@{}}
\toprule

\multirow{2}{*}{\textbf{Method}}
& \multirow{2}{*}{\textbf{Obs.}}
& \multicolumn{2}{c}{\textbf{F-G}}
& \multicolumn{2}{c}{\textbf{C-G}} \\

\cmidrule(lr){3-4}
\cmidrule(lr){5-6}

&
& \textbf{SR}$\uparrow$
& \textbf{SPL}$\uparrow$
& \textbf{SR}$\uparrow$
& \textbf{SPL}$\uparrow$ \\

\midrule

CMA~(\citeauthor{Krantz2020BeyondTN})
& Pano.
& 31.2 & 27.9
& 35.5 & 32.5 \\

RDP~(\citeauthor{wang2025rethinking})
& RGB-D
& 48.6 & 42.7
& 40.9 & 35.1 \\

Seq2Seq~(\citeauthor{anderson2018vision})
& Pano.
& 35.0 & 33.4
& 33.1 & 31.0 \\

HNR~(\citeauthor{wang2024lookahead})
& Pano.
& 33.0 & 29.6
& 40.9 & 37.3 \\

\rowcolor{rowcolor}
\textbf{\ours{}}\textsuperscript{*}
& Single
& 67.0 & 60.4
& 42.2 & 36.4 \\

\rowcolor{rowcolor}
\textbf{\ours{} (w/ action)}
& Single
& \textbf{79.5} & \textbf{75.8}
& \textbf{63.4} & \textbf{59.0} \\

\bottomrule
\end{tabular}
}

\vspace{0.2em}
\par
{\raggedright\tiny
\textsuperscript{*} NF uses the full training
data mixture (H+RS+I).
\par}

\captionof{table}{
\textbf{VLNVerse Results.}
Performance on val-unseen splits of the fine- and
coarse-grained tasks.
}
\label{tab:vlnverse}

\end{minipage}
\hfill
\begin{minipage}[t]{0.60\textwidth}
\vspace{0pt}
\centering

\includegraphics[
    width=\linewidth,
    height=5.cm,
    keepaspectratio
]{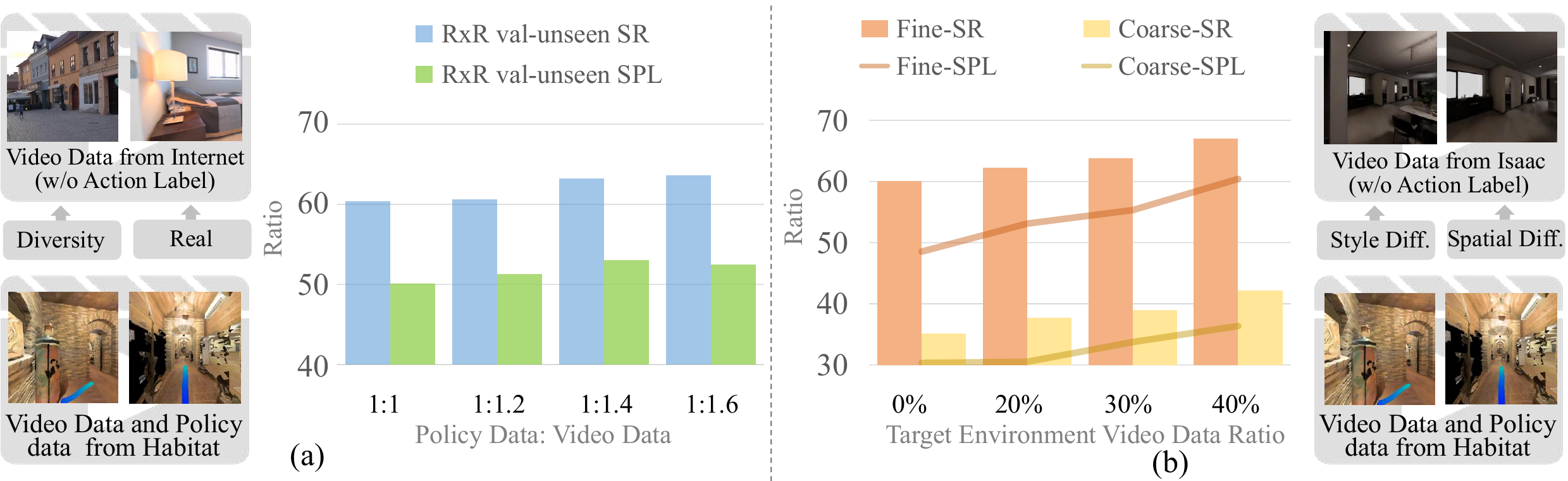}

\captionof{figure}{
\textbf{{Effect of training data composition.}}
(a) Effect of the video-to-policy data ratio on RxR-CE Unseen.
(b) Effect of target-domain video proportions during Stage II on VLNVerse fine- and coarse-grained val-unseen tasks.
}
\label{fig:data}

\end{minipage}

\vspace{-0.5em}
\end{figure}

\noindent\textbf{Vision-and-language navigation.}
As shown in Table~\ref{tab:vln-ce}, \ours{} achieves
59.8\% SR and 54.7\% SPL on R2R-CE, and 63.6\% SR and
52.5\% SPL on RxR-CE. Compared with the best baseline for
each metric, these represent gains of 1.6/0.7 and 4.0/3.1
percentage points in SR/SPL, respectively.
These results demonstrate improved task completion with
RGB-only observations.

\noindent\textbf{Point-goal navigation.}
In Table~\ref{tab:pg}, \ours{} improves over the best baselines
by 17.1/14.6 percentage points in SR/SPL on Sys1-PG Home
and 0.60/1.2 points on Sys1-PG Commercial, showing larger
gains in residential scenes despite using no depth input.
On VLNVerse-PG, the SR/SPL margins increase from 3.4/0.5
points in the static setting to 9.2/6.9 points with moving NPCs.
The static-to-dynamic SR drop is also smaller
(5.9 versus 11.7 points), suggesting greater robustness
to the evaluated dynamic obstacles.

\noindent\textbf{VLNVerse and additional action supervision.}
Table~\ref{tab:vlnverse} shows that the base model surpasses
the best baseline on fine-grained~(825 episodes) navigation by 18.4/17.7
percentage points in SR/SPL, but remains less competitive
on coarse-grained instructions~(2505 episodes).
Additional action-labeled VLNVerse training yields the best
results on both splits: 79.5\% SR and 75.8\% SPL on
fine-grained navigation, and 63.4\% SR and 59.0\% SPL
on coarse-grained navigation.
The corresponding SR gains over the base model are 12.5
and 21.2 points, highlighting the benefit of in-domain
action-labeled training, particularly for coarse-grained navigation.
Evaluation details of VLNVerse-PG and VLNVerse-PG-NPC are provided in the Appendix.

\subsection{Additional NF Data and Target-Domain Video Adaptation}
\label{sec:video-adaptation}
\paragraph{Scaling additional NF data.}
Figure~\ref{fig:data}(a) fixes the Policy corpus and increases
the amount of NF data. The ratio $1{:}1$ includes only
observations associated with the 2.3M Policy samples;
ratios $1{:}1.2$, $1{:}1.4$, and $1{:}1.6$ introduce an
additional 0.46M, 0.92M, and 1.38M NF samples, respectively.
{At $1{:}1$, Policy+NF achieves 60.4/50.1 SR/SPL. Adding 0.46M--1.38M NF samples further improves SR from 60.6 to 63.6.}

\begin{wraptable}{l}{0.48\columnwidth}
    \centering

    \caption{{\textbf{Real-Scene NF Training Ablation.}
We compare models trained with the full data configuration (Policy: H; NF: H+R+S+I), with and without additional real-scene scan data for NF training. Evaluation is conducted over 600 episodes in unseen real-world 3DGS scenes.}}
\label{tab:real-exp}
    \label{tab:real_world_nf_ablation}

    \fontsize{8pt}{9pt}\selectfont
    \setlength{\tabcolsep}{1.5pt}
    \renewcommand{\arraystretch}{1.10}

    \begin{tabular*}{\linewidth}{
        @{\extracolsep{\fill}}lrrrrr@{}
    }
        \toprule

        Real data
        & SR$\uparrow$
        & SPL$\uparrow$
        & OSR$\uparrow$
        & TL
        & NE$\downarrow$ \\

        \midrule

        Without
        &58.33 &42.68 &72.50 &8.73 &2.81 \\

        With
        &64.33 &45.67 &76.83 &8.89 &2.31 \\

        \bottomrule
    \end{tabular*}
\end{wraptable}
\paragraph{Target-scene NF adaptation.}
Figure~\ref{fig:data}(b) reports target-scene video
proportions of 0\%, 20\%, 30\%, and 40\%.
{Both settings start from the same Habitat-only Stage-I checkpoint and match source replay, Policy updates, and total optimizer updates. The 0\% setting continues Habitat-only Policy+NF training, while the 40\% setting retains the same Policy replay and adds RoomTour3D, Sekai, and Isaac videos for NF, with Isaac comprising 40\% of the complete Stage-II NF mixture (including replay).}
At the final setting, fine-grained SR/SPL improve
from 60.1/48.5 to 67.0/60.4, and coarse-grained
SR/SPL improve from 35.1/30.3 to 42.2/36.4.

\paragraph{{Real-scene NF adaptation.}}
{As shown in Table~}\ref{tab:real_world_nf_ablation} {using NF videos from five 3DGS scenes and evaluating on five disjoint scenes (600 episodes), additional NF supervision improves SR/SPL from 58.33/42.68 to 64.33/45.67 and reduces NE from 2.81 m to 2.31 m. Physical trials further improve success from 3/10 to 6/10; test locations are excluded from NF training but overlap the held-out evaluation scenes.}

\begin{figure*}[t]
\centering
\includegraphics[width=1.0\linewidth]{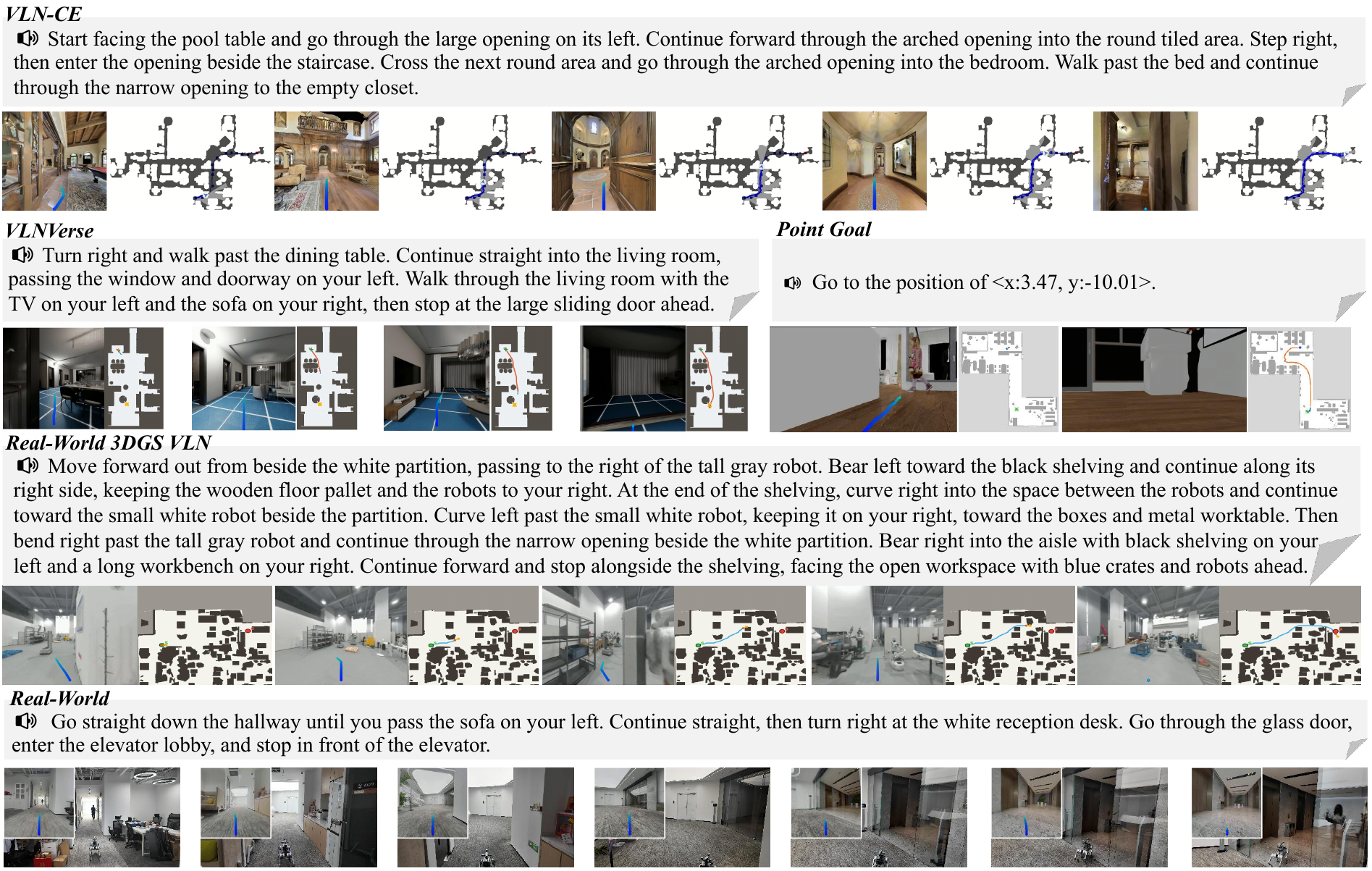}
\caption{{
\textbf{Qualitative examples across environments and benchmarks.}
Representative visualizations on VLN-CE, VLNVerse, point-goal navigation, and real-world environments.
}}
\label{fig:exp}
\end{figure*}

\begin{figure}[t]
\centering
\includegraphics[width=1.0\columnwidth]
{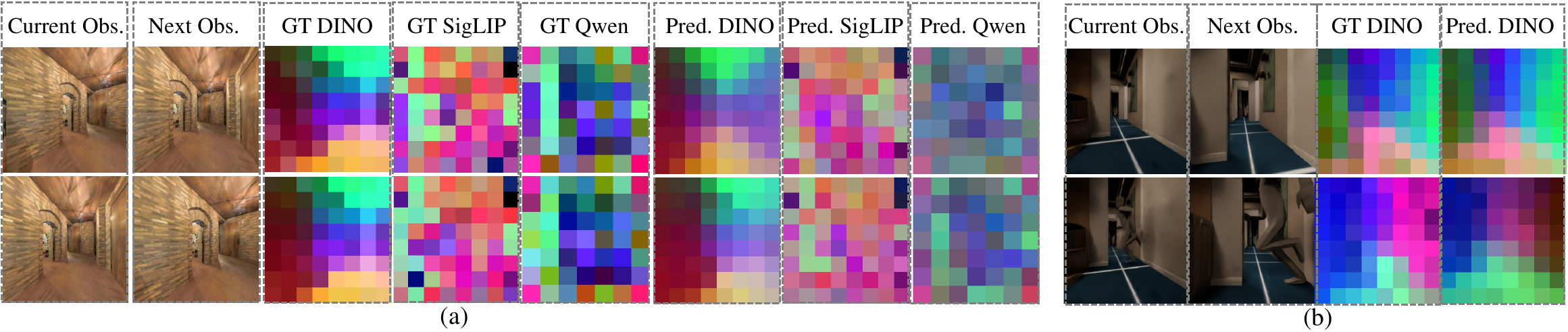}
\caption{
\textbf{Visualization of visual representations and future feature prediction.}
(a) Two consecutive observations and their representations encoded by DINOv2, SigLIP2, and Qwen3-VL, along with the future representations predicted by NaviWAM.
(b) NaviWAM captures the approximate shape of unseen dynamic obstacles in the predicted DINOv2 feature space, despite being trained without dynamic obstacles.
}
\label{fig:encoder}
\end{figure}

\subsection{Ablation Study}
\label{sec:ablation}

\paragraph{Prediction objectives.}
Table~\ref{tab:task} {compares Policy (P), next-frame
prediction (NF), and trajectory-conditioned forward
dynamics (FD). P+NF uses a P:NF ratio of 1:1.6,
while P+NF+FD uses 1:1.6:1.
With Policy supervision fixed, adding NF at a 1:1
ratio (only Habitat data for NF) improves SR/SPL by 1.5/2.2 points on RxR-CE
and 2.5/1.5 on VLNVerse-Fine.
Increasing the NF ratio to 1.6 yields further gains
of 3.2/2.4 and 6.9/11.9 points, respectively.
Adding FD further improves RxR-CE by 1.3/2.1
points but degrades VLNVerse-Fine by 12.5/13.8
points relative to P+NF.
We therefore adopt P+NF, as NF requires no action
labels and can leverage additional video--instruction
pairs, unlike trajectory-conditioned FD.}

\paragraph{Visual representations.}
We replace WAM's visual encoder while preserving the VLM task--history interface in Table~\ref{tab:encoder}. Each replacement changes both the current-frame input and the NF target. DINOv2~\citep{oquab2024dinov2} outperforms SigLIP2~\citep{tschannen2025siglip2} and Qwen3-VL~\citep{bai2025qwen3vl}, improving SR/SPL over Qwen3-VL by 2.6/1.9 points. Its advantage also appears in NE and nDTW, supporting DINOv2 as the default representation for the shared predictor. Because inputs and targets change together, this is an encoder-configuration comparison rather than an isolated test of the NF target.

\paragraph{History selection.}
In Table~\ref{tab:sampling}, TDHS achieves 63.6 SR and 52.5 SPL, compared with 60.6/51.3 for temporal-only sampling and 56.9/46.9 for diversity-only sampling. Retaining visual diversity in addition to recent frames improves SR by 3.0 points, while adding temporal context to diversity sampling improves it by 6.7. The combined sampler also gives the lowest NE and highest nDTW among these variants. The results support using recency and visual diversity together to select the route history presented to the VLM.

\paragraph{{NF video-source ablation.}}
{In Table~}\ref{tab:training_data_ablation}, {with Habitat Policy supervision fixed, Internet videos improve both benchmarks without Isaac, while Isaac provides particularly strong gains on VLNVerse-Fine. Combining both sources achieves the best performance,suggesting complementary benefits from the two video sources under the evaluated data mixtures. These comparisons reflect actual data mixtures rather than equal-volume source contributions.}
\begin{table*}[t]
\vspace{-0.4em}
\centering

\begin{minipage}[t]{0.32\linewidth}
\centering
\tiny
\setlength{\tabcolsep}{1.4pt}
\renewcommand{\arraystretch}{1.05}

\captionof{table}{
Ablation on Vision Encoders in WAM.
}
\label{tab:encoder}

\vspace{0.2em}

\begin{tabular}{>{\raggedright\arraybackslash}p{0.39\linewidth}cccc}
\toprule
\textbf{Encoder}
& \textbf{NE}$\downarrow$
& \textbf{nDTW}$\uparrow$
& \textbf{SR}$\uparrow$
& \textbf{SPL}$\uparrow$ \\
\midrule

SigLIP2
& 6.08 & 60.8 & 59.7 & 50.0 \\

Qwen3-VL
& 5.72 & 60.5 & 61.0 & 50.6 \\

\rowcolor{rowcolor}
DINOv2
& 5.35 & 63.1 & 63.6 & 52.5 \\

\bottomrule
\end{tabular}
\end{minipage}
\hfill
%
\begin{minipage}[t]{0.32\linewidth}
\centering
\tiny
\setlength{\tabcolsep}{1.1pt}
\renewcommand{\arraystretch}{1.05}

\captionof{table}{
Ablation on Training Objectives in WAM.
}
\label{tab:task}

\vspace{0.2em}

\begin{tabular}{>{\raggedright\arraybackslash}p{0.39\linewidth}cccc}
\toprule
\textbf{Task}
& \textbf{xSR}$\uparrow$
& \textbf{xSPL}$\uparrow$
& \textbf{fSR}$\uparrow$
& \textbf{fSPL}$\uparrow$ \\
\midrule

P
& 58.9 & 47.9 & 57.6 & 47.0 \\

P + NF + FD
& 64.9 & 54.6 & 54.5 & 46.6 \\

\rowcolor{rowcolor}
P + NF 
& 63.6 & 52.5 & 67.0 & 60.42 \\

\bottomrule
\end{tabular}
\end{minipage}
\hfill
%
\begin{minipage}[t]{0.32\linewidth}
\centering
\tiny
\setlength{\tabcolsep}{1.4pt}
\renewcommand{\arraystretch}{1.05}

\captionof{table}{
Ablation on History Sampling Strategies in VLM.
}
\label{tab:sampling}

\vspace{0.2em}

\begin{tabular}{>{\raggedright\arraybackslash}p{0.39\linewidth}cccc}
\toprule
\textbf{Sampling}
& \textbf{NE}$\downarrow$
& \textbf{nDTW}$\uparrow$
& \textbf{SR}$\uparrow$
& \textbf{SPL}$\uparrow$ \\
\midrule

Diversity Only
& 5.77 & 60.3 & 56.9 & 46.9 \\

Temporal Only
& 5.72 & 61.0 & 60.6 & 51.3 \\

\rowcolor{rowcolor}
TDHS
& 5.35 & 63.1 & 63.6 & 52.5 \\

\bottomrule
\end{tabular}
\end{minipage}

\vspace{-0.5em}
\end{table*}

{With current Patch features fixed, future Pool targets achieve comparable performance to Patch targets (RxR-CE: 63.6/52.5 vs. 63.8/52.6; VLNVerse-Fine: 67.0/60.4 vs. 68.1/59.8). Conversely, with future Pool fixed, current Patch features improve SR/SPL by 2.0/1.4 and 3.5/4.1 points, respectively. These results highlight the greater importance of spatial detail in current observations, while suggesting that patch-level future targets, though used by default, are not essential to the gains from shared Policy–NF training.}

\paragraph{{Shared prediction and feature granularity.}}
{We compare two predictor designs in Table~}\ref{tab:architecture_feats_ablation}{: Shared uses the same dual-stream DiT prediction blocks for both Policy and NF, whereas Separate uses independently parameterized dual-stream DiTs for the two tasks. Both retain the same trainable VLM conditioning pathway. Trained with identical data through both stages, Shared improves Patch/Patch SR/SPL from 59.0/48.3 to 63.6/52.5 on RxR-CE and from 63.4/56.3 to 67.0/60.4 on VLNVerse-Fine, consistently outperforming Separate across all feature settings.}

\begin{table*}[!t]
    \centering

    \begin{minipage}[t]{0.48\textwidth}
        \vspace{0pt}
        \centering

\caption{{\textbf{Training Data Ablations.}
H, R, S, and I denote Habitat, RoomTour3D,
Sekai, and Isaac, respectively.
Policy supervision is fixed to Habitat,
while NF video sources vary.
Results are reported as SR/SPL on RxR-CE
and VLNVerse-Fine val-unseen.}}

        \label{tab:training_data_ablation}

        \fontsize{9pt}{10pt}\selectfont
        \setlength{\tabcolsep}{2.5pt}
        \renewcommand{\arraystretch}{1.10}

        \begin{tabular*}{\linewidth}{
            @{\extracolsep{\fill}}lrrrr@{}
        }
            \toprule

            \multirow{2}{*}{Training data}
            & \multicolumn{2}{c}{RxR-CE}
            & \multicolumn{2}{c}{Verse-F} \\

            \cmidrule(lr){2-3}
            \cmidrule(l){4-5}

            & SR$\uparrow$ & SPL$\uparrow$
            & SR$\uparrow$ & SPL$\uparrow$ \\

            \midrule

            \quad H
            & 60.4 & 50.1
            & 60.1 & 48.5 \\

            \quad H + R + S
            &62.6 &51.3 &61.8 & 48.9 \\

            \quad H + I
            &62.0 &50.8 &66.2 &58.4 \\

            \quad H + R + S + I
            & 63.6 & 52.5
            & 67.0 & 60.4 \\

            \bottomrule
        \end{tabular*}
    \end{minipage}\hfill%
    \begin{minipage}[t]{0.46\textwidth}
        \vspace{0pt}
        \centering

      \caption{{\textbf{Predictor and Feature Ablations.}
Shared and Separate denote parameter sharing predictors. Current denotes visual input and Target
is target
representations.}}
\label{tab:architecture_feats_ablation}
        \label{tab:architecture_ablation}

        \scriptsize
        \setlength{\tabcolsep}{2pt}
        \renewcommand{\arraystretch}{1.08}

        \resizebox{\linewidth}{!}{%
        \begin{tabular}{@{}lccrrrr@{}}
            \toprule

            \multirow{2}{*}{\shortstack{Policy--NF\\sharing}}
            & \multicolumn{2}{c}{Visual features}
            & \multicolumn{2}{c}{RxR-CE}
            & \multicolumn{2}{c}{Verse-F} \\

            \cmidrule(lr){2-3}
            \cmidrule(lr){4-5}
            \cmidrule(l){6-7}

            & Current & Target
            & SR$\uparrow$ & SPL$\uparrow$
            & SR$\uparrow$ & SPL$\uparrow$ \\

            \midrule

            \multirow{3}{*}{Shared}
            & Patch & Patch
            & 63.6 & 52.5
            & 67.0 & 60.4 \\

            & Patch & Pool
            & 63.8 & 52.6
            & 68.1 & 59.8 \\

            & Pool & Pool
            & 61.8 & 51.2
            & 64.6 & 55.7 \\

            \midrule

            \multirow{3}{*}{Separate}
            & Patch & Patch
            & 59.0 & 48.3
            & 63.4 & 56.3 \\

            & Patch & Pool
            & 61.2 & 50.4
            & 64.2 & 57.1 \\

            & Pool & Pool
            & 58.6 & 47.5
            & 62.8 & 54.6 \\

            \bottomrule
        \end{tabular}%
        }
    \end{minipage}

\end{table*}

\subsection{Qualitative Examples and Discussion}
Figure~\ref{fig:exp} illustrates navigation under different task specifications in simulation and real-world scenes. The real-world examples demonstrate the same task-to-trajectory interface with remote inference and onboard control. They complement the quantitative simulation results without constituting a separate real-world benchmark.
Figure~\ref{fig:encoder} visualizes NF feature grids for different encoders and scenes with moving NPCs. The examples make the spatial organization of the prediction targets visible and complement the encoder ablation. Their colors are visualization outputs, not calibrated labels of traversability or prediction accuracy.

\section{Conclusion}
\label{sec:conclusion}
We presented NaviWAM, which couples trajectory prediction (Policy) with next-frame feature prediction (NF) through a shared dual-stream predictor under task--history conditioning. NF supervision leverages labeled trajectories and additional videos, enabling target-scene adaptation with source Policy replay without future-frame generation at inference. Experiments validate this framework while revealing limitations in coarse-grained navigation and the benefits of target-domain action supervision. Future work will explore more task-adaptive prediction objectives and broader real-world transfer.

\subsection*{AI use statement}
Generative AI tools were used to assist with English translation and language editing, manuscript organization and drafting, LaTeX formatting, and the generation of visual references for figure design. They were not used to design or conduct experiments or to generate experimental data. The authors reviewed and verified all AI-assisted content and assume full responsibility for the final content of this work.

\bibliographystyle{iclr2027_conference}
\bibliography{reference}

\newpage
\section{Appendix}
\label{sec:appendix}

\subsection{Additional Method Details}

\subsubsection{Shared Prediction and Supervision Paths}
\label{app:coupling}

NaviWAM uses a shared dual-stream predictor for trajectory prediction
(Policy) and next-frame feature prediction (NF). In a Policy call,
the trajectory stream receives noisy waypoints, while the visual stream
receives current-frame features and a learned future-feature placeholder.
In an NF call, the visual stream receives current-frame features and a
noisy future-feature grid, while learned action queries replace the
trajectory input. Task conditioning selects the prediction objective,
and each call supervises its corresponding velocity field.

\paragraph{Shared and task-specific parameters.}
The visual input merger and dual-stream backbone are reused by both
tasks. During NF prediction, learned action queries interact with visual
tokens through joint self-attention, providing a gradient path from the
NF loss to the shared visual- and action-stream transformations. The
loss also reaches the trainable VLM language blocks and multimodal
projector through the task--history context. These components are
subsequently reused for Policy prediction. The trajectory input encoder
and trajectory output head receive supervision from the Policy loss.
Source-navigation replay therefore retains a direct training signal for
the trajectory interface during video-based adaptation.

The forward-dynamics (FD) variant in the objective ablation conditions
future-feature prediction on the ground-truth trajectory. NF instead
uses learned action queries, allowing the same prediction interface to
process video--instruction pairs without waypoint labels.

\paragraph{Patch-level prediction targets.}
NF predicts the spatial grid of features extracted from the subsequent
frame by the frozen visual encoder. Each target token corresponds to an
image patch, preserving local visual information rather than reducing
the frame to a single pooled descriptor. The prediction objective
operates directly in feature space, without RGB reconstruction. The
current-frame features remain clean conditioning inputs in both tasks.

\subsubsection{History Selection and Feature Reuse}
\label{app:history}

\begin{figure*}[ht]
\centering
\includegraphics[width=1.0\linewidth]{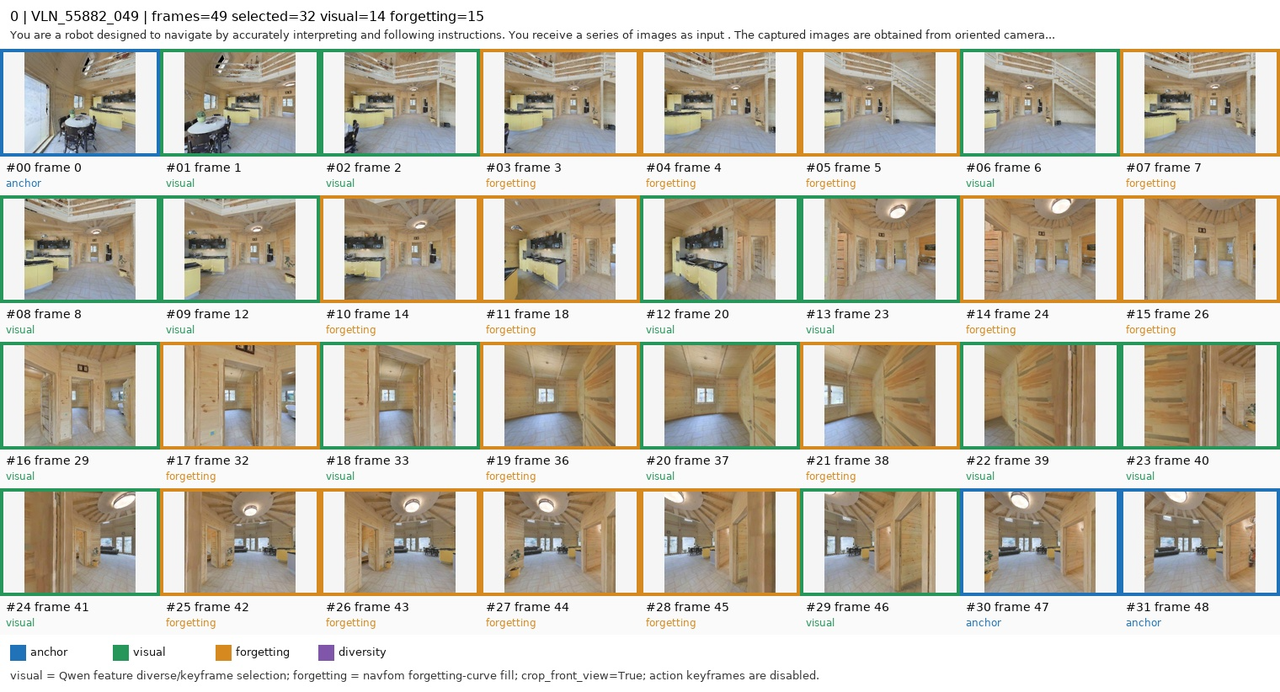}
\caption{Examples of historical frames selected by combining temporal and visual-diversity sampling.
}
\label{fig:app-sample}
\end{figure*}

TDHS combines recency-based sampling with visual-diversity selection,
as illustrated in Figure~\ref{fig:app-sample}. For each observation,
we spatially mean-pool the VLM vision features, normalize the resulting
vector, project it to $d_{\mathrm h}=256$ dimensions using a fixed
random seed, and normalize it again. Cosine distance between these
descriptors guides farthest-point sampling, initialized with the
current frame.

The diversity component retains distinct past views, while the temporal
component preserves recent context. We merge the selected indices,
remove duplicates, and sort the retained frames chronologically. Frame
selection uses only observations available at the current decision
step. The compact descriptors are used for selection; the selected
frames enter the VLM through its native visual-token pathway.

Frozen per-frame visual features and selection descriptors can be cached
for reuse. The VLM's multimodal context is computed from the task text
and the selected observation sequence.

\subsection{Implementation Details and Hyperparameters}
\label{app:parameter}

\paragraph{Model initialization and trainable modules.}
We initialize the VLM with Qwen3-VL-4B-Instruct and use pretrained
DINOv2-S as the WAM visual encoder. The 256.6M-parameter WAM, including
its MMDiT backbone and trajectory encoder and decoder, is trained from
scratch. We train the VLM language blocks, multimodal projector, and
WAM. The VLM token embeddings, visual backbone, language-model output
head, and DINOv2-S remain frozen. VLN and PointGoal use separately
trained models. 

\paragraph{Task-specific visual inputs.}
The VLN configuration uses up to 32 input frames, including the current
observation. TDHS, implemented as TV-mix, combines anchor frames,
visual-diversity selection, and recency-based forgetting-curve sampling.
The visual-selection ratio applies to the non-mandatory frame budget;
the visual and temporal quotas are allocated within the total budget.
The PointGoal model uses only the current RGB observation,
$\mathbf O_{\leq t}=[\mathbf I_t]$, together with the task-provided
relative goal expressed as text. Subsequent frames supply NF targets
during training. Table~\ref{tab:implementation-hyperparameters}
summarizes the model, sampling, and inference settings.

\begin{table}[t]
\centering
\small
\setlength{\tabcolsep}{5pt}
\caption{Model, history-selection, and flow-matching settings.
The history-selection parameters apply to the base VLN configuration;
PointGoal uses the current frame only.}
\label{tab:implementation-hyperparameters}
\begin{tabular}{p{0.56\linewidth}p{0.35\linewidth}}
\toprule
\textbf{Parameter} & \textbf{Value} \\
\midrule
VLM initialization & Qwen3-VL-4B-Instruct \\
WAM visual encoder & DINOv2-S \\
WAM parameter count & 256.6M \\
Descriptor dimension $d_{\mathrm h}$ & 256 \\
\midrule
VLN input-frame budget & 32, including current frame \\
PointGoal input-frame budget & 1, current frame only \\
Visual share of non-mandatory slots & 0.5 \\
Minimum visual / temporal quotas & 4 / 4 \\
Descriptor projection seed & 3407 \\
Similarity tie tolerance & 0.001 \\
\midrule
Number of flow-time buckets & 1000 \\
Training noise repetitions per sample & 4 \\
Inference solver & Explicit Euler \\
Inference integration steps & 8 \\
\bottomrule
\end{tabular}
\end{table}

\paragraph{Flow matching and inference.}
For $q\in\{\mathrm{Policy},\mathrm{NF}\}$, the targets are
$\mathbf Y_t^{\mathrm{Policy}}=\mathbf A_t^{\mathrm{gt}}$ and
$\mathbf Y_t^{\mathrm{NF}}=\mathbf V_{t+1}^{\mathrm{gt}}$.
Following \eqref{eq:flow_interpolation}, the corrupted input and
velocity target are
\begin{equation}
\mathbf Y_{t,\tau}^{q}
=(1-\tau)\mathbf N^q+\tau\mathbf Y_t^q,
\qquad
\mathbf F_t^{q,\star}=\mathbf Y_t^q-\mathbf N^q,
\label{eq:implementation-flow-target}
\end{equation}
where $\mathbf N^q$ is standard Gaussian noise with the same shape as
the target. Training uses 1000 flow-time buckets and four noise
realizations per sample. Navigation step $t$ and flow time $\tau$ are
distinct: $t+1$ denotes the subsequent observation selected as the NF
target, whereas $\tau$ indexes the noise-to-target interpolation.

At inference, we use eight explicit Euler steps with
$\tau_i=i/8$ and $\Delta\tau=1/8$ for $i=0,\ldots,7$,
following \eqref{eq:prediction_integration}. Navigation invokes only
Policy, denormalizes the predicted trajectory, and passes it to the
controller for execution. The visual stream processes the current
features and learned placeholder without sampling an NF prediction.

\paragraph{Adaptive loss weighting.}
We balance Policy and NF supervision using an adaptive coefficient
computed from running loss statistics. Let $j$ index optimizer updates.
The training objective is
\begin{equation}
\mathcal L_j
=
\mathcal L_{\mathrm{Policy}}
+
\lambda_j\mathcal L_{\mathrm{NF}},
\qquad
\lambda_j=0.35\,s_j.
\label{eq:adaptive_loss_weight}
\end{equation}
Both stages use this weighting scheme: $\lambda_1$ and $\lambda_2$ in
the main-text objectives are instantiated by the update-dependent
coefficient $\lambda_j$ in their respective stages. The Policy
coefficient remains fixed at $1$.

We set $s_j=1$ for the first $1{,}500$ optimizer updates. Subsequently,
the scale is adjusted using exponential moving averages (EMAs) of the
Policy loss and the base-weighted NF loss, with an EMA decay of $0.98$
and a target NF-to-Policy loss contribution ratio of $0.7$. The Policy
loss EMA is lower-bounded by $0.04$ when computing the scale. We clip
$s_j$ to $[0.05,1]$, giving an effective NF weight in
$[0.0175,0.35]$. The statistics are detached from the computation graph
and maintained independently on each distributed training worker.

\subsection{Video Data and Supervision Accounting}
\label{app:video-data}

\begin{figure*}[ht]
\centering
\includegraphics[width=1.\linewidth]{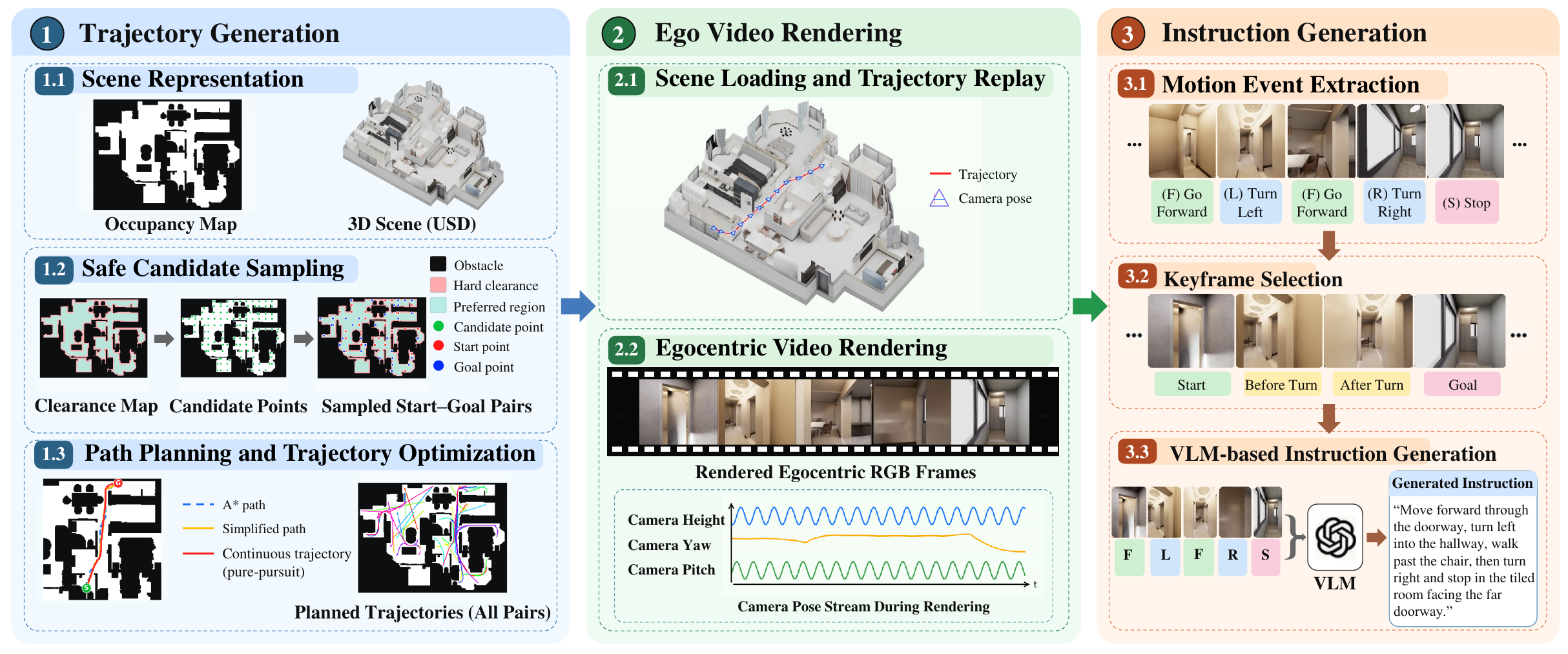}
\caption{
Automated generation of egocentric navigation videos and instructions. We first sample start–goal pairs with sufficient obstacle clearance from scene occupancy maps and generate continuous navigation trajectories through path planning and trajectory refinement. The trajectories are then replayed in 3D scenes to render egocentric RGB videos with variations in camera height and orientation. Finally, we extract motion events, including forward movement, turns, and stopping, and select keyframes at the start, before and after turns, and at the goal. A VLM combines these visual observations with the motion sequence to generate corresponding navigation instructions, yielding paired video–instruction data.
}
\label{fig:data-collect}
\end{figure*}

\begin{figure*}[t]
    \centering
    \includegraphics[width=1.0\linewidth]
    {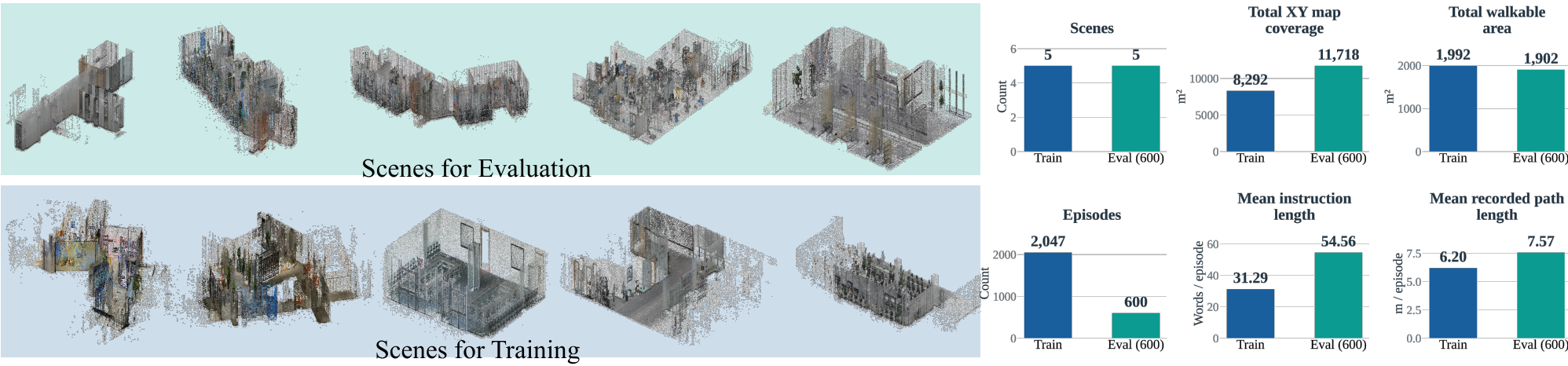}
    \caption{{\textbf{Real-World 3DGS Training and Evaluation Scenes.}
    Five reconstructed scenes are used for NF training,
    while five disjoint scenes are reserved for evaluation.
    The accompanying statistics summarize scene extent,
    traversable area, instruction length, and trajectory length.}}
    \label{fig:sup-real-scene}
\end{figure*}
\subsubsection{Real-World 3DGS Data Collection and Evaluation}
\label{app:real-3dgs}

{We construct an additional NF dataset using 3DGS reconstructions
of real-world scenes, with five scenes for training and five
disjoint scenes reserved for evaluation.
From the five training scenes, we render 2,047 episodes
containing 120,742 RGB frames along collected trajectories,
paired with corresponding navigation instructions.
These video--instruction pairs provide NF supervision only;
their trajectories are not used as target-scene Policy labels.
During adaptation, Policy supervision remains exclusively
from source-navigation replay.}

{For evaluation, the five held-out scenes contain 600
episodes.}
Figure~\ref{fig:sup-real-scene} {visualizes the training and
evaluation scenes and summarizes their scene areas,
instruction lengths, and trajectory lengths.
Across the training scenes, evaluation scenes, and
600-episode diagnostic subset, the corresponding statistics
are 31.29/56.11/54.56 words for instruction length,
6.20/7.82/7.57 m for horizontal trajectory length,
8,292.12/11,717.88/11,717.88 m$^2$ for XY bounding-box area,
and 1,992.34/1,901.97/1,901.97 m$^2$ for traversable-grid area.
The area statistics describe map extents and traversable grids,
rather than Gaussian-point occupancy.}

{We additionally conduct preliminary physical-robot trials
at locations excluded from NF training but overlapping the
five held-out reconstructed evaluation scenes.
These trials provide complementary evidence of physical
execution, rather than an independent additional scene split.}

\subsubsection{Data Pools and Sample Counts}

The source VLN corpus contains approximately 2.3M processed samples
from R2R-CE and RxR-CE. Each sample includes a task instruction, visual
observations, and corresponding waypoint labels. Its visual sequence
supplies an NF target, while its waypoint labels supply a Policy
target. Additional video--instruction pairs are sampled from RoomTour3D,
Sekai, and the Isaac collection and are used only for NF supervision.

Table~\ref{tab:data-pools} lists the available pools. Counts refer to
processed training samples or clips, rather than unique raw videos or
scenes. The selected subset from each pool depends on the training
mixture.

\begin{table}[t]
\centering
\small
\setlength{\tabcolsep}{4pt}
\caption{Available training pools. Counts are approximate. Source
navigation supplies both Policy and NF targets; the additional video
pools supply NF targets only.}
\label{tab:data-pools}
\begin{tabular}{llll}
\toprule
Pool & Size & Counted unit & Supervision \\
\midrule
R2R-CE + RxR-CE & 2.3M & Navigation samples & Policy + NF \\
RoomTour3D & 0.3M & Constructed clips & NF \\
Sekai & 0.3M & Sampled clips & NF \\
Isaac collection & 1.0M & Video--instruction samples & NF \\
\bottomrule
\end{tabular}
\end{table}

\subsubsection{Additional-Video Sampling and Policy-Update Matching}
\label{app:video-scaling}

\paragraph{Policy-to-NF sample ratio.}
Let $N_{\mathrm p}=2.3$M denote the number of source Policy samples,
and let $N_{\mathrm v}$ denote the number of NF samples, including
those derived from the source VLN corpus. A Policy-to-NF ratio of
$1{:}r$ specifies
\begin{equation}
N_{\mathrm v}=rN_{\mathrm p},
\qquad
N_{\mathrm{extra}}=(r-1)N_{\mathrm p}.
\label{eq:app-video-counts}
\end{equation}
At $1{:}1$, both Policy and NF are trained using the same 2.3M source
VLN samples, with no additional videos. Increasing the ratio adds
video--instruction samples for NF while leaving the source Policy
corpus unchanged. The $1{:}1.2$, $1{:}1.4$, and $1{:}1.6$ configurations
therefore add 0.46M, 0.92M, and 1.38M NF samples, respectively.

For each configuration, the additional samples are drawn from the
RoomTour3D, Sekai, and Isaac pools. We record the source-wise
composition of the selected samples, including the contribution from
Isaac scenes. At $1{:}1.6$, the selected additional data comprise
approximately 0.3M RoomTour3D samples, 0.3M Sekai samples, and 0.78M
Isaac samples. Together with the source-associated NF samples, this
yields 3.68M NF samples. The 1.0M Isaac count in
Table~\ref{tab:data-pools} denotes the available pool, from which the
0.78M samples are selected for this configuration.

\paragraph{Matched Policy optimization.}
In the data-amount study, each configuration traverses its NF corpus
for one epoch. With more NF samples, the mixed-training schedule also
produces more source-Policy updates. We therefore match the number of
Policy-supervised optimizer updates across all four configurations to
that of the largest-video configuration, $1{:}1.6$. Configurations with
fewer videos receive additional Policy updates sampled from the same
source VLN corpus until this common budget is reached.

Thus, both the waypoint-labeled dataset and the number of
Policy-supervised optimizer updates are fixed across the data-amount
comparison. Repeated sampling for these additional updates does not
change the dataset counts in Table~\ref{tab:video-amount}. The varying
quantity is the amount of additional NF video data.

{For the direct Policy-only versus Policy+NF comparison, both models use the same 2.3M Habitat navigation samples and have matched Policy-supervised update counts and total optimizer updates, following the training schedule of the largest paired-data configuration (approximately 30K optimizer updates). Policy-only achieves 58.9/47.9 SR/SPL on RxR-CE, while Policy+NF at the 1:1 ratio achieves 60.4/50.1. This controlled comparison isolates the contribution of NF without introducing additional video samples.}

\begin{table}[t]
\centering
\small
\setlength{\tabcolsep}{5pt}
\caption{{Video-amount study on RxR-CE validation-unseen. Every
configuration trains both Policy and NF. The source Policy corpus and
number of Policy-supervised optimizer updates are matched across
configurations. Sample counts describe the NF corpus; SR and SPL are
percentages.}}
\label{tab:video-amount}
\begin{tabular}{ccccc}
\toprule
Policy : NF samples & Total NF samples & Additional NF samples & SR & SPL \\
\midrule
$1{:}1$   & 2.30M & 0     & {60.4} & {50.1} \\
$1{:}1.2$ & 2.76M & 0.46M & 60.6 & 51.3 \\
$1{:}1.4$ & 3.22M & 0.92M & 63.2 & 53.0 \\
$1{:}1.6$ & 3.68M & 1.38M & 63.6 & 52.5 \\
\bottomrule
\end{tabular}
\end{table}

Table~\ref{tab:video-amount} gives the scores for
Figure~\ref{fig:data}(a). Among the configurations with additional
videos, SR increases from 60.6 to 63.2 and 63.6, while SPL reaches 53.0
at $1{:}1.4$ and is 52.5 at $1{:}1.6$. The largest mixture achieves
the highest SR in this sweep, whereas the intermediate mixture
achieves the highest SPL.

\subsubsection{Synthetic Video--Instruction Construction}

Figure~\ref{fig:data-collect} illustrates the Isaac data-collection
pipeline. Occupancy and clearance maps identify feasible start--goal
pairs. Planned paths are refined into continuous trajectories and
replayed in the simulator to render egocentric RGB sequences. Camera
pose and traversal speed are varied during rendering.

We extract motion events along each route and select keyframes at the
start, around turns, and at the goal. A VLM uses the selected visual
observations and motion events to generate the corresponding route
instruction. The resulting video--instruction pairs supply NF training
samples. Scene geometry and planned trajectories are used to construct
the recordings; the generated trajectories are not used as Policy
targets in the video-based training recipe.

{All Isaac samples used in the main full-mixture training and Stage-II adaptation are collected exclusively from VLNVerse training scenes. None of these scenes overlap with the VLNVerse val-unseen evaluation split.}

\subsubsection{Stage-II Video Adaptation and Source Replay}

Stage II starts from a common Habitat-only
Stage-I checkpoint and performs offline video
adaptation with source-navigation replay.
The 0\% control continues Habitat-only
Policy+NF training. For nonzero target-scene
video proportions, additional RoomTour3D,
Sekai, and Isaac video--instruction pairs
provide NF supervision, while Policy targets
remain exclusively from Habitat replay.

The target-scene proportion is defined as
the fraction of Isaac samples in the complete
Stage-II NF mixture, including Habitat replay.
All settings use matched source Policy replay,
Policy-supervised updates, and total optimizer
updates. Thus, the 0\%-to-40\% comparison
evaluates the combined effect of additional
Internet and target-scene NF supervision,
rather than isolating Isaac videos alone.

Isaac videos are collected from VLNVerse
training scenes, disjoint from the val-unseen
evaluation scenes.

\begin{table}[t]
    \centering
    \small
    \setlength{\tabcolsep}{5pt}
    \caption{{\textbf{RoomTour3D Pseudo-Action Ablation.}
    The NF video mixture is fixed at H+R+S+I.
    We compare Habitat-only Policy supervision with
    additional RoomTour3D pseudo-action supervision.
    Results are reported as SR/SPL (\%).}}
    \label{tab:roomtour-pseudo}
    \begin{tabular}{lcc}
        \toprule
        Policy supervision & RxR-CE & VLNVerse-Fine \\
        \midrule
        Habitat only & 63.6/52.5 & 67.0/60.4 \\
        {Habitat + RoomTour3D pseudo-actions}
        & {63.9/52.6} & {67.8/60.6} \\
        \midrule
        Improvement & {+0.3/+0.1} & {+0.8/+0.2} \\
        \bottomrule
    \end{tabular}
\end{table}

\subsubsection{RoomTour3D Pseudo-Action Construction and Ablation}
\label{app:roomtour-pseudo}

{We further investigate whether RoomTour3D camera trajectories
can provide complementary Policy supervision.
Using released video frames and geometry-derived camera poses,
we construct approximate waypoint labels from five-frame windows.
A window is retained only when all four consecutive transitions
approximately match Habitat-compatible actions: 0.25 m forward
motion or 30$^\circ$ in-place rotation, subject to displacement
and rotation tolerances. Each accepted transition is interpolated
into two half-steps, yielding eight future
$[x,y,\mathrm{yaw}]$ waypoint targets.
The metric positions are derived from RoomTour3D's released
projected coordinates, without independent physical calibration.}

{Our filtering retains 9,264 out of 944,235 measurable
four-transition windows (0.98\%), predominantly forward motions.
This limited coverage provides a relatively small set of
action-labeled samples compared with the full video corpus.}

{To evaluate their contribution, we keep the NF video mixture
fixed at H+R+S+I and compare Habitat-only Policy supervision
against additional RoomTour3D pseudo-action supervision.
As shown in }Table~\ref{tab:roomtour-pseudo}, {adding pseudo-actions
improves RxR-CE SR/SPL from 63.6/52.5 to 63.9/52.6 and
VLNVerse-Fine from 67.0/60.4 to 67.8/60.6.
These results demonstrate that geometry-derived pseudo-actions
provide complementary benefits to NF supervision, although
their gains are modest under our strict action-consistency
filtering protocol.}

\subsection{Additional Results and Comparison Scope}

\subsubsection{Target-Scene Video Mixtures}
\label{app:mixture-results}

Table~\ref{tab:target-mixtures} reports the full results for the four
target-scene video proportions in Figure~\ref{fig:data}(b):
$0\%$, $20\%$, $30\%$, and $40\%$. These configurations vary video
composition, with target-scene videos
providing NF supervision.

\begin{table}[t]
\centering
\small
\setlength{\tabcolsep}{7pt}
\caption{{Target-scene Video Composition Ablation on VLNVerse.
Both the 0\% and 40\% configurations start from the same Stage-I checkpoint and use matched source replay, Policy-supervised updates, and total optimizer updates. The target-scene proportion denotes the Isaac share of the complete Stage-II NF mixture, including Habitat replay. SR and SPL are percentages.}}
\label{tab:target-mixtures}
\begin{tabular}{ccccc}
\toprule
& \multicolumn{2}{c}{VLNVerse-Fine}
& \multicolumn{2}{c}{VLNVerse-Coarse} \\
\cmidrule(lr){2-3}\cmidrule(lr){4-5}
Target-scene video proportion & SR & SPL & SR & SPL \\
\midrule
$0\%$  & 60.12 & 48.54 & 35.09 & 30.32 \\
$20\%$ & 62.30 & 53.12 & 37.72 & 30.52 \\
$30\%$ & 63.76 & 55.32 & 38.92 & 33.74 \\
$40\%$ & 67.03 & 60.42 & 42.16 & 36.36 \\
\bottomrule
\end{tabular}
\end{table}

\begin{table}[t]
\centering
\small
\setlength{\tabcolsep}{4pt}
\caption{FutureNav configurations and additional-data context.
FutureNav's external-data counts follow its original reporting
convention. NaviWAM uses 1.38M additional NF-only samples.
SR and SPL are percentages.}
\label{tab:futurenav-context}
\begin{tabular}{llcccc}
\toprule
& & \multicolumn{2}{c}{R2R-CE} & \multicolumn{2}{c}{RxR-CE} \\
\cmidrule(lr){3-4}\cmidrule(lr){5-6}
Configuration & Additional data & SR & SPL & SR & SPL \\
\midrule
FutureNav-4B, VLN-CE only & --- & 55.1 & 50.1 & 54.5 & 46.0 \\
FutureNav-8B, VLN-CE only & --- & 55.5 & 51.4 & 53.3 & 45.4 \\
FutureNav-4B, full data & 10,457K (reported) & 65.4 & 61.3 & 60.9 & 52.8 \\
FutureNav-8B, full data & 10,435K (reported) & 64.3 & 60.3 & 63.9 & 54.8 \\
\midrule
NaviWAM & 1.38M (NF-only) & 59.8 & 54.7 & 63.6 & 52.5 \\
\bottomrule
\end{tabular}
\end{table}

All four metrics increase across the reported settings. Relative to
the zero-target-video reference, the $40\%$ configuration improves
fine-grained SR/SPL by 6.91/11.88 percentage points and coarse-grained
SR/SPL by 7.07/6.04 percentage points. These results describe navigation
performance after NF adaptation with source Policy replay.

\subsubsection{Waypoint Supervision and Additional Training Data}
\label{app:comparison}
\begin{figure*}[ht]
\centering
\includegraphics[width=1.0\linewidth]{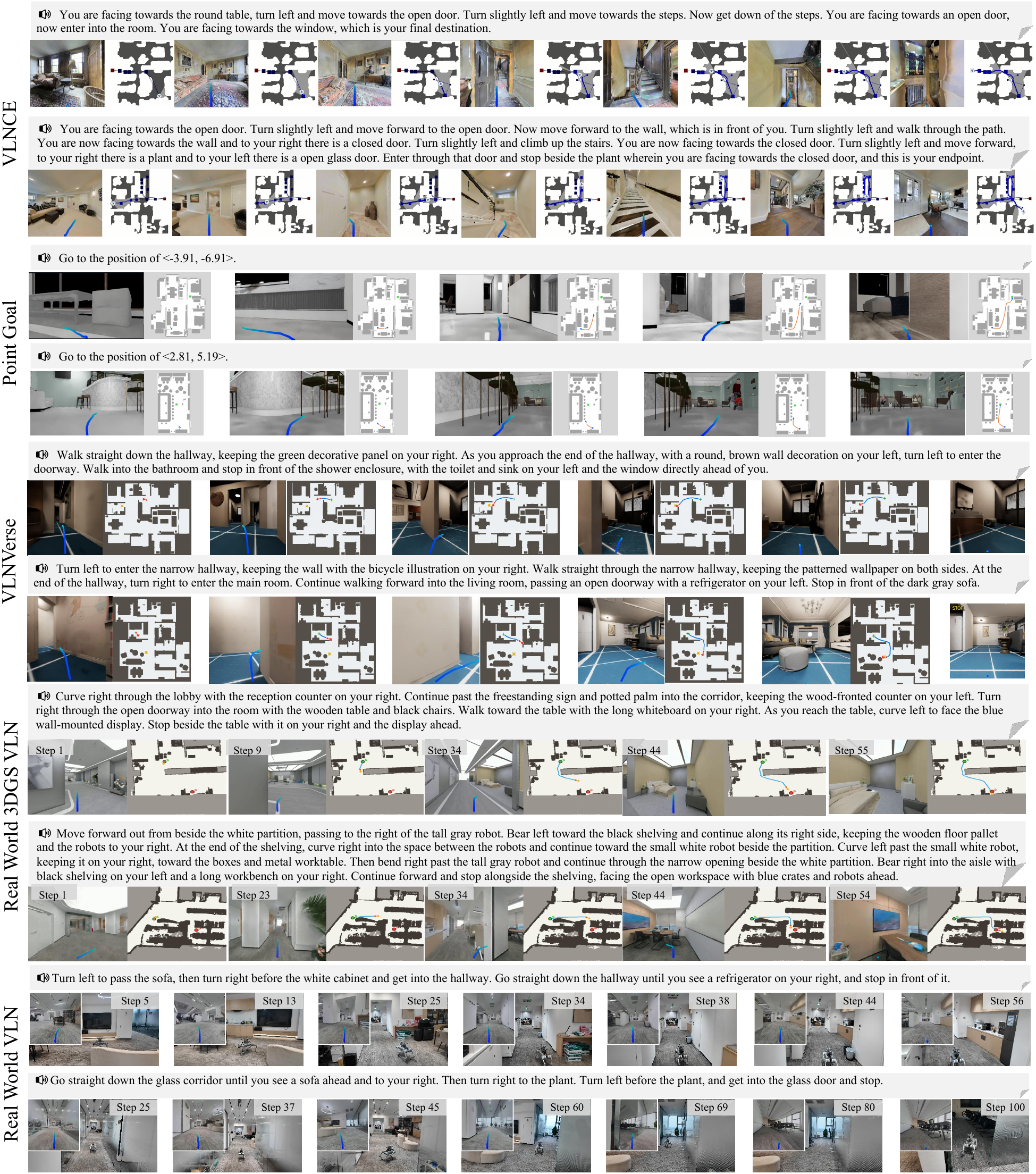}
\caption{{More qualitative examples across environments and benchmarks.}}
\label{fig:app-exp}
\end{figure*}

The main VLN-CE comparison uses the VLN-CE-only FutureNav
configurations reported by \citet{Zhang2026FutureNav}, which are
trained without additional navigation data. NaviWAM also obtains its
Policy targets from source VLN-CE, while its additional video samples
supply NF supervision only.

Table~\ref{tab:futurenav-context} includes FutureNav's full-data
configurations for completeness. The FutureNav results and external-data
counts are reproduced from the cited paper. For NaviWAM, the additional
data count refers to processed video--instruction samples used for NF.

\subsubsection{Simulation and Real-World Examples}

Figure~\ref{fig:app-exp} presents qualitative navigation examples
across simulated benchmarks and real-world environments. In the
real-world examples, RGB observations are transmitted to a remote
RTX 4090 for inference, and the onboard controller executes the
predicted waypoints. The examples illustrate the task-to-trajectory
interface under different instructions and goal specifications.

\end{document}